\documentclass[10pt,twocolumn,letterpaper]{article}

\PassOptionsToPackage{table}{xcolor}
\usepackage[pagenumbers]{cvpr}
\usepackage{booktabs}    %
\usepackage{multirow}    %
\usepackage{makecell}    %
\usepackage{graphicx}    %
\usepackage{url}
\usepackage{amsmath}
\definecolor{cvprblue}{rgb}{0.21,0.49,0.74}
\usepackage[breaklinks,colorlinks,allcolors=cvprblue]{hyperref}
\usepackage[capitalize]{cleveref}
\usepackage{url}            %
\usepackage{booktabs}       %
\usepackage{amsfonts}       %
\usepackage{nicefrac}       %
\usepackage{microtype}      %
\usepackage{xcolor}         %
\usepackage{graphicx}
\usepackage{enumitem}
\usepackage{wrapfig}
\usepackage{makecell}
\usepackage{bbm}
\usepackage{subcaption}
\usepackage{newtxtext}

\usepackage{capt-of}

\definecolor{meshbrown}{HTML}{B93030}
\definecolor{meshpink}{HTML}{BA03BB}
\definecolor{meshblue}{HTML}{467191}

\crefname{figure}{Fig.}{Figs.}
\Crefname{figure}{Fig.}{Figs.}
\crefname{section}{Sec.}{Secs.}
\Crefname{section}{Sec.}{Secs.}

\usepackage{booktabs}
\usepackage{multirow}

\definecolor{sectionblue}{RGB}{220,239,246}
\definecolor{methodpink}{RGB}{242,231,239}
\definecolor{refgray}{gray}{0.48}

\newcommand{\sectionrow}[2]{%
  \multicolumn{#1}{@{}l@{}}{%
    \cellcolor{sectionblue}#2%
  }\\
}

\newcommand{\methodname}{\textsc{IDEdit}}

\title{IDEdit: IDentity-Preserving Post-Training for Faithful Video Editing}

\author{%
Yidong Huang\textsuperscript{1,2}\thanks{Work done during an internship at Adobe Research.} \quad
Subhojyoti Mukherjee\textsuperscript{1} \quad
Krishna Kumar Singh\textsuperscript{1} \quad
Trung Bui\textsuperscript{1}\\
Branislav Kveton\textsuperscript{1} \quad
Yong Jae Lee\textsuperscript{1} \quad
Mohit Bansal\textsuperscript{2}\\[0.35em]
\textsuperscript{1}{Adobe Research} \quad
\textsuperscript{2}{UNC Chapel Hill}\\[0.35em]
{\small\url{https://idedit-adobe.github.io/}}
}

\begin{document}
\maketitle

\begin{abstract}
{}
Instruction-based video editing requires executing the desired
transformation while preserving the underlying content, structure,
and motion of the source video. However, existing evaluation and reward signals
struggle to distinguish intended edits from unintended changes: 
vision-language models often overlook subtle spatial and temporal
distortions, while pixel-based metrics penalize legitimate appearance
transformations. 
To address these limitations, we introduce
\methodname{}, a task-aware, 4D-informed preservation score that
explicitly evaluates regional appearance preservation
and spatiotemporal structural consistency. By leveraging spatial masking, monocular depth estimation,
and optical flow, \methodname{} provides preservation
signals that remain reliable under substantial appearance transformations.
Moreover, beyond evaluation, we leverage these signals to improve
video editing through preservation-guided data curation
and reinforcement fine-tuning, where our 4D preservation
score serves as a reward alongside instruction-following
feedback.
Across roughly 2,000 edited videos, \methodname{} achieves the
highest preservation failure detection AUROC among automatic
metrics (0.835 overall), while showing stronger alignment with
human preservation judgments across local and global edits.
At the same training budget of 200K video pairs, filtering
with \methodname{} raises Kiwi-Edit's FiVE-Bench editing
accuracy from 42.4\% to 58.2\% and reduces perceptual error
in unedited regions. As an RFT reward, \methodname{} nearly
halves structure distance relative to base Kiwi-Edit
(85.48 to 43.57). Human evaluators also favor the resulting
edits for preservation, with a net preference margin of
35.8 percentage points over the base model.
\end{abstract}    
\section{Introduction}
\label{sec:intro}
Recent advances in generative video models have enabled
expressive instruction-based video-to-video editing,
allowing users to modify object attributes, local scene
content, and global visual styles through natural
language~\cite{Kiwi-Edit2026,zhao2026sana,vace,ju2025editverse}.
Despite rapid progress in visual synthesis and prompt
adherence, a fundamental bottleneck remains:
\emph{weak identity preservation}~\cite{
li2025five,chen2026ivebench,gao2026vefx}.
Unlike unconstrained video generation, faithful video
editing requires transforming designated visual attributes
while strictly preserving the underlying identity of the
subject and scene. When an edit modifies an object's
appearance, material, or style, current editors frequently
distort its underlying structure, pose, or temporal
trajectory, or introduce unintended changes into background.

\begin{figure*}[t]
    \centering
    \includegraphics[width=\textwidth]{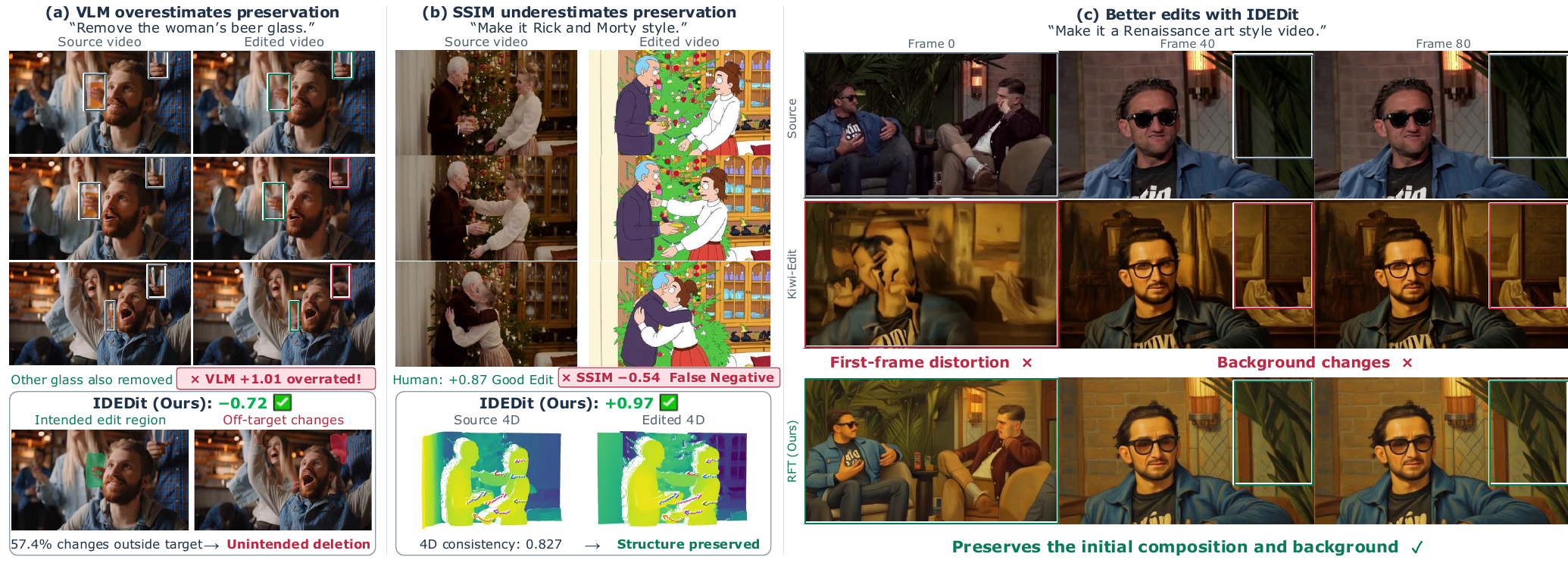}
\vspace{-20pt}
    \caption{
\textbf{Evaluating and improving faithful video editing.}
(a) VLMs overlook unintended changes, while
(b) pixel-based metrics penalize valid edits.
(c) \methodname{}-guided reinforcement finetuning improves source preservation.
Scores marked with $+$/$-$ are per-metric z-scores
standardized across evaluated videos; others are raw values.
{}{}{}
}
    \label{fig:teaser}
\vspace{-18pt}
\end{figure*}

A promising paradigm for diagnosing and improving generative editors is to leverage automated reward signals for evaluation, dataset curation, and post-training~\cite{ju2025editverse,he2025openve,liang2026goku}. Existing pipelines typically rely on vision-language models (VLMs) to judge instruction following, visual quality, and content preservation~\cite{gao2026vefx}, or apply perceptual metrics such as SSIM~\cite{SSIM} and LPIPS~\cite{zhang2018perceptual} to measure source--edit similarity. However, both families of metrics struggle to capture fine-grained edit preservation. 
VLM-based evaluators primarily assess semantic correctness
and overall visual quality rather than fine-grained
source preservation, frequently assigning high scores
to edits that exhibit subtle object deformation,
background drift, pose shifts, or temporal instability. {}{} Conversely, pixel- and perceptual-similarity metrics can penalize legitimate appearance changes, material changes, or artistic stylization. 
This creates a fundamental dilemma:
\textbf{semantic similarity is often too permissive
(Fig.~\ref{fig:teaser}a), whereas pixel similarity is
too restrictive (Fig.~\ref{fig:teaser}b)}~\cite{Kim_2025_CVPR,gao2026vefx,wu2026cocoedit}.

\begin{figure*}[t]
    \centering
    \includegraphics[width=\textwidth]{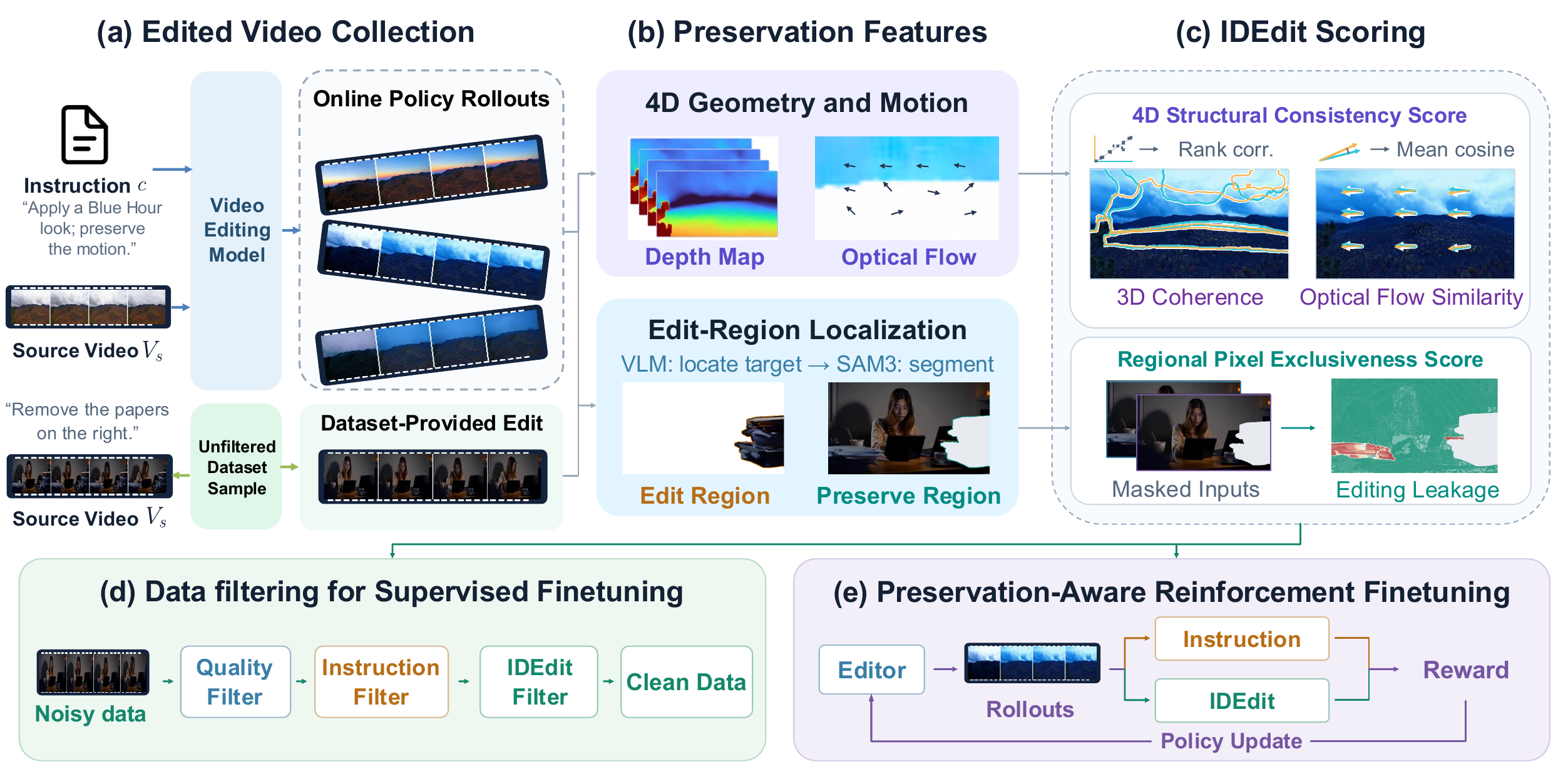}
\vspace{-24pt}
    \caption{
    \textbf{Overview of \methodname{}.}
(a) We collect edited videos from offline datasets and online
policy rollouts. (b,c) \methodname{} evaluates source preservation
through regional pixel exclusiveness and 4D spatiotemporal
consistency. The resulting signals are used for
(d) filtering training data for SFT and
(e) guiding RFT jointly with instruction-following rewards.
    {}{}
    }
    \label{fig:method}
    {}
\vspace{-18pt}
\end{figure*}

To address this limitation, we introduce \methodname{},
a structured, 4D-aware identity preservation score
for instruction-based video editing, and demonstrate
how it can improve video editing models through
SFT data filtering and RL post-training.
Because video identity spans evolving viewpoints and frames
rather than a single 2D image, we decompose each source
and edited video into tracked regional masks and evaluate
4D spatiotemporal consistency through monocular depth
estimation and dense optical flow.
This enables access to appearance-invariant structural
and temporal signals, such as unedited background regions,
relative 3D scene geometry, and motion dynamics, that
are not explicitly captured by pixel-level or VLM-based
similarity metrics,
allowing us to evaluate whether an edit preserves
the underlying scene structure and dynamics despite
changes in visual appearance (Fig.~\ref{fig:teaser}a,b).
From these signals, we derive two complementary
preservation scores (Fig.~\ref{fig:method}b,c):
regional pixel exclusiveness
(Sec.~\ref{sec:local_preservation}) and
4D spatiotemporal consistency, encompassing geometric
and motion preservation
(Sec.~\ref{sec:structural_preservation}).
{}
{}~{}

Next, we leverage \methodname{} to directly improve
video editing models through two training
strategies (Sec.~\ref{sec:curation_and_rl}).
For supervised fine-tuning (SFT), we combine \methodname{}
with instruction-following and visual-quality signals
to filter noisy synthetic training pairs, retaining edits
that faithfully execute the requested transformation while
preserving source identity (Sec.~\ref{sec:filtering}).
For reinforcement fine-tuning (RFT), we jointly optimize
4D preservation and instruction-following rewards,
encouraging models to perform the desired edits while
maintaining scene geometry and motion
(Sec.~\ref{sec:rl}).

Our experiments demonstrate the importance of source preservation
in both evaluation and model training. Across roughly 2,000 edited
videos, \methodname{} achieves the highest preservation failure
detection AUROC among automatic metrics (0.835 overall), along
with the strongest Spearman correlations with human judgments
on both local and global edits. This distinction also matters
for data curation. With the training budget fixed at 200K Goku
pairs, \methodname{} filtering helps Kiwi-Edit preserve regions
outside the edit target, reducing unedited-region LPIPS from
107.3 with unfiltered pairs to 99.9, a 43.7\% reduction relative
to base Kiwi-Edit. The filtered model also executes the requested
edits more accurately, raising FiVE-Bench editing accuracy from
42.4\% to 58.2\% and surpassing the base model's 53.5\%.
Fine-tuning JoyAI-Video-Edit on filtered pairs likewise improves
both editing accuracy and motion fidelity over its base model.
For RFT, combining geometry and motion yields lower structure
distance and better motion alignment than either reward component
alone. Human evaluators also prefer the resulting edits to those
from base Kiwi-Edit on both source preservation and instruction
following, with net preference margins of 35.8 and 31.6 percentage
points, respectively.

\section{Related Work}
\label{sec:related}

\noindent\textbf{Instruction-based video editing and data curation.}
Instruction-guided visual editing was established in the image domain by InstructPix2Pix~\cite{brooks2023instructpix2pix}.
Early video editors preserve source content and temporal coherence through attention control, feature correspondences, and cross-frame propagation~\cite{wu2023tune,qi2023fatezero,ceylan2023pix2video,geyer2023tokenflow,yang2023rerender,cong2024flatten,liu2024video,li2024vidtome}.
Recent approaches extend editing to localized, reference-guided, and instruction-driven settings~\cite{gu2024videoswap,fan2024videoshop,vace,Yu_2025_ICCV,Kiwi-Edit2026,Mai_2026_CVPR,ju2025editverse,ICLR2026_b940430f}.
Meanwhile, large-scale curation pipelines construct synthetic source--instruction--target triplets to improve editing diversity and controllability~\cite{qin2024instructvid2vid,wu2025insvie,NEURIPS2025_160e9ef2,bai2026scaling,he2025openve,liang2026goku,Huang_2026_CVPR,zi2026refvideo}.
However, automatically constructed pairs can contain incomplete edits, unintended changes, or near-identity outputs.
Our work explicitly evaluates preservation when selecting editing pairs, rather than relying solely on overall editing quality.

\noindent\textbf{Reward models and evaluation for generative editing.}
General video benchmarks evaluate perceptual quality, temporal coherence, and physical plausibility~\cite{huang2024vbench,zheng2025vbench2}, while editing-specific benchmarks assess instruction compliance and source fidelity~\cite{li2025five,chen2026ivebench,he2025openve,gao2026vefx}.
Learned preference rewards provide optimization signals for visual generation~\cite{xu2023imagereward,ma2025hpsv3,Liu2025VideoReward}.
Recent editing rewards incorporate human preferences, spatial reasoning, and content consistency~\cite{ICLR2026_4d68af30,ICLR2026_381ceeae,pmlr-v306-long26a,wu2026cocoedit,Kim_2025_CVPR}.
More directly, Align-A-Video and VIVA apply reward-guided optimization to video editing~\cite{Wang_2025_CVPR,cong2026viva}, while geometry-aware rewards have been explored for video generation~\cite{Wang2026WorldR1,an2026vggrpo}.
However, holistic editing rewards may not reliably capture unintended changes to source identity, geometry, background content, and motion.
In contrast, we explicitly model edit-conditioned preservation through task-aware regional pixel and 4D spatiotemporal consistency signals, leveraging them for both SFT data filtering and reward-guided post-training.

\noindent\textbf{Content, structural, and temporal preservation.}
Prior editing methods constrain unintended changes through spatial blending, attention control, and feature propagation~\cite{avrahami2022blended,Hertz2023Prompt2Prompt,qi2023fatezero,geyer2023tokenflow,Wang2024COVEUT}.
Video-specific approaches further exploit optical flow, feature correspondences, and motion control to preserve temporal and structural consistency~\cite{cong2024flatten,yang2023rerender,gu2024videoswap,mou2024revideo,tu2024motioneditor,Tu_2025_ICCV,chang2026geometry,Lee_2026_CVPR}.
Generic similarity measures such as SSIM and LPIPS~\cite{SSIM,zhang2018perceptual} cannot directly distinguish permissible appearance changes from unwanted structural or motion changes.
Recent advances in video segmentation, point tracking, optical flow, and monocular geometry estimation provide complementary cues~\cite{ravi2025sam,carion2025sam3segmentconcepts,cotracker,teed2020raft,yang2024depth,lin2025depth,wang2025vggt}.
Crucially, what should remain unchanged depends on the edit: global restyling should preserve geometry and motion, whereas localized edits must also protect unrelated content.
We therefore separate spatial, structural, and temporal preservation, and apply the appropriate constraints according to the editing instruction.
\section{4D-Aware Identity Preservation Reward}
\label{sec:method}

Given source video $V_s$, edit instruction $c$,
and edited video $V_e$, faithful editing requires
executing the intended transformation while preserving
the identity of the subject and scene.
Existing VLM-based rewards can assess instruction compliance and visual quality, but often rely on
holistic semantic judgments rather than fine-grained
source--edit comparisons. Without explicit spatial
alignment and temporal correspondence, they may
overlook subtle object deformation, background drift,
or motion inconsistencies
~\cite{gao2026vefx,wu2026cocoedit}.

To address this limitation, we decompose preservation
into two complementary aspects (Sec.~\ref{sec:task_preservation}).
First, we identify the intended editing region using
instruction-grounded video masks and measure regional
pixel exclusiveness to detect unintended changes outside
the edit (Sec.~\ref{sec:local_preservation}).
Second, for appearance transformations where geometry
and motion should remain invariant, we evaluate
4D spatiotemporal consistency by comparing the relative
depth structure and optical flow of the source and edited
videos (Sec.~\ref{sec:structural_preservation}).
Finally, we combine these signals according to the
editing task to construct a preservation score
(Sec.~\ref{sec:preservation_score}), which guides
both data filtering for SFT and reward-based
optimization (Sec.~\ref{sec:curation_and_rl}).

\subsection{Task-Dependent Preservation Hierarchy}
\label{sec:task_preservation}

A central dilemma in evaluating video editing is that semantic similarity is too permissive of structural drift, whereas pixel similarity is too restrictive of valid appearance changes. We resolve this dilemma by distinguishing regions that should remain unchanged from those where appearance should change.

Specifically, \textbf{outside the edited region}, unchanged background content should exhibit strict pixel-level alignment with the source video across camera motion; any modification in this domain constitutes collateral edit leakage. \textbf{Inside the edited region},
appearance may legitimately change, rendering direct
pixel comparison unreliable. For appearance-based edits,
such as recoloring or stylization, preserving source
identity instead requires maintaining the underlying
4D spatiotemporal structure, encompassing 3D
scene geometry and time as the fourth dimension that
captures scene motion. {}~{}

This two-part decomposition naturally accommodates
different editing instructions through a spatiotemporal
binary mask
$\Omega_{\text{edit}}\in\{0,1\}^{T\times H\times W}$,
where $\Omega_{\text{edit}}^{(t)}$ indicates the intended
editing region at frame $t$.
We define the complementary preservation mask as
$\Omega_{\text{pres}}=\mathbf{1}-\Omega_{\text{edit}}$,
where $\mathbf{1}$ denotes an all-ones tensor of the
same dimensions. For localized object or attribute edits,
$\Omega_{\text{edit}}$ tracks the intended editing target
across frames, enforcing pixel exclusiveness on the
complementary region $\Omega_{\text{pres}}$.
When geometry and motion should remain unchanged,
we additionally evaluate 4D spatiotemporal consistency.
For global style or appearance transformations,
$\Omega_{\text{edit}}=\mathbf{1}$ and
$\Omega_{\text{pres}}=\mathbf{0}$, relaxing pixel-level
preservation while enforcing geometric and motion
consistency across the full scene.

\subsection{Regional Pixel Exclusiveness}
\label{sec:local_preservation}

For localized edits, a primary preservation failure is
edit leakage, where unintended modifications affect
unrelated objects or background regions. Inspired by
region-aware preservation in image editing~\cite{wu2026cocoedit},
we extend this principle to videos by localizing the
intended editing region $\Omega_{\text{edit}}$ and tracking
it consistently across frames.

\noindent\textbf{Instruction-grounded edit localization.}
We combine a VLM~\cite{qwen38} with SAM3~\cite{carion2025sam3segmentconcepts} to localize and track the
intended editing target. While the VLM can interpret
fine-grained editing instructions, it lacks precise
pixel-level segmentation. Conversely, SAM3 provides
accurate segmentation and temporal tracking but may
struggle to resolve complex editing intent from language. 
We therefore use the VLM to identify the intended
editing target and predict its bounding box, which
serves as a spatial prior to guide SAM3 in generating
frame-wise masks $\Omega_{\text{edit}}^{(t)}$,
as illustrated in Fig.~\ref{fig:method}(b).
For object addition, we track the target in $V_e$;
otherwise, we use $V_s$.

\noindent\textbf{Editing leakage scoring.}
Directly computing masked SSIM over preserved regions may
overlook small but significant collateral edits, as the
score is dominated by unchanged pixels. Instead, we
measure the fraction of actual changes occurring outside
the intended editing region, as illustrated in
Fig.~\ref{fig:method}(c).
Specifically, we construct a binary change map
$C_t \in \{0,1\}^{H\times W}$ from the smoothed
pixel-wise MSE between $V_s$ and $V_e$.
For each frame containing detected changes, we compute
the leakage ratio
$
\ell_t =
\frac{
\sum_p C_t(p)
\left(1-\widetilde{\Omega}_{\text{edit}}^{(t)}(p)\right)
}{
\sum_p C_t(p)
},
$
where $p$ indexes spatial pixels and
$\widetilde{\Omega}_{\text{edit}}^{(t)}$ denotes the
dilated binary edit mask to tolerate boundary
inaccuracies.
We define the regional pixel exclusiveness score as
$S_{\text{pix}}(V_s,V_e;\Omega_{\text{pres}})
=1-L_{\text{leak}}$, where $L_{\text{leak}}$
averages $\ell_t$ over frames with detected changes
and is set to zero if no changes are detected.
Further implementation details are provided in
Appendix~\ref{app:pixel_implementation}.

\subsection{Geometry and Motion Consistency}
\label{sec:structural_preservation}

While regional pixel preservation detects unintended
changes outside the edit, it cannot assess structural
consistency where appearance is intentionally modified.
Feature-based similarity, such as DINO~\cite{caron2021emerging}, is more robust
to appearance changes but does not explicitly capture
scene preservation. For appearance/style-changing edits, preserving
source identity requires maintaining the underlying 3D
shape and spatial relationships. We therefore evaluate
preservation through complementary geometric and temporal
consistency signals.

\noindent\textbf{Spatial geometric consistency.}
To assess whether the edited video preserves the
underlying scene geometry, we compare the relative
depth structure of corresponding frames in $V_s$ and $V_e$.
Monocular depth provides a lightweight and efficiently
computable proxy for 3D scene geometry, capturing the
relative spatial ordering of scene surfaces while
enabling direct frame-wise comparison.
Direct depth distances are sensitive to scale mismatches 
between independently estimated depth maps. We therefore adopt Spearman
rank correlation to compare relative depth ordering,
providing a scale-invariant measure of geometric consistency.
For efficient large-scale evaluation, we employ the frozen,
feed-forward Depth Anything 3 (DA3)~\cite{lin2025depth},
avoiding costly iterative reconstruction (Fig.~\ref{fig:method}b).
We independently estimate depth maps $D_s^{(t)}$ and
$D_e^{(t)}$ for up to 12 uniformly sampled frames.
For each frame, we compute rank correlation $\rho_t$
over valid pixels (Fig.~\ref{fig:method}c) and map its temporal average from
$[-1,1]$ to $[0,1]$ to obtain the video-level
geometric preservation score:
$
S_{\text{3D}} =
\frac{1+\operatorname{mean}_{t}(\rho_t)}{2}
$.
This measures overall relative geometric agreement
without requiring absolute depth alignment.
{}
{} {}

\noindent\textbf{Temporal motion consistency.}
Frame-wise geometry alone cannot capture inconsistent
motion over time. Let $F_s^{(t)}$ and $F_e^{(t)}$ denote
optical flow fields between consecutive frames of
$V_s$ and $V_e$, respectively (Fig.~\ref{fig:method}b).
We map the mean cosine similarity between source and
edited flow vectors from $[-1,1]$ to $[0,1]$ to obtain
the motion consistency score
\[
S_{\text{flow}} =
\frac{\operatorname{mean}_{t\in\mathcal{T},\,p\in\mathcal{P}_t}
\cos\big(F_s^{(t)}(p),F_e^{(t)}(p)\big)+1}{2},
\]
where $\mathcal{T}$ denotes the sampled temporal
intervals and $\mathcal{P}_t$ the valid motion pixels (Fig.~\ref{fig:method}c). 

We combine spatial geometric and temporal motion
consistency through linear scalarization, a standard
approach to multi-objective optimization:
$
S_{\text{4D}}(V_s,V_e;\Omega_{\text{edit}})
= \lambda_{\text{3D}} S_{\text{3D}}
+ \lambda_{\text{flow}} S_{\text{flow}},
$
where $\lambda_{\text{3D}}$ and $\lambda_{\text{flow}}$
balance geometric and motion preservation.
Further implementation details are provided in
Appendix~\ref{app:geometry_motion_implementation}.
\subsection{Unifying Evaluation, Filtering, and Post-Training}
\label{sec:preservation_score}

Following the spatial decomposition in
Sec.~\ref{sec:task_preservation}, we evaluate preservation
through two complementary signals: regional pixel
exclusiveness $S_{\text{pix}}$ outside the intended edit,
and 4D spatiotemporal consistency $S_{\text{4D}}$
within regions where appearance changes are permitted.
We combine regional pixel exclusiveness and 4D
spatiotemporal consistency into a unified preservation score:
$
S_{\text{pres}}(V_s,V_e,c)
= \alpha_{\text{pix}} S_{\text{pix}}(V_s,V_e;\Omega_{\text{pres}})
+ \alpha_{\text{4D}} S_{\text{4D}}(V_s,V_e;\Omega_{\text{edit}}),
$ 
where $\alpha_{\text{pix}}$ and $\alpha_{\text{4D}}$ are
task-dependent weights.
For global appearance transformations, we set
$\alpha_{\text{pix}}=0$ to permit changes across the frame;
for object addition or removal, we set
$\alpha_{\text{4D}}=0$ to allow the intended geometric changes. {}~{}

\section{Preservation-Guided SFT and RFT}
\label{sec:curation_and_rl}
A key challenge in both supervised and reinforcement
fine-tuning is the lack of explicit supervision for
source preservation. In SFT, noisy synthetic training
pairs may contain unintended changes, while in RFT,
instruction-following rewards may favor edits that
satisfy the instruction at the expense of source
consistency. Our preservation score addresses this
shared limitation in two complementary ways:
as a criterion for filtering high-quality training
pairs in SFT (Sec.~\ref{sec:filtering}), and as a
reward signal to steer model optimization toward
faithful editing in RFT (Sec.~\ref{sec:rl}).
{}{}
\subsection{Preservation-Guided Data Filtering for SFT}
\label{sec:filtering}

Instruction-based video editors rely heavily on synthetic
paired training data, which often contain incomplete edits,
unintended background changes, or structural and temporal
distortions. While \methodname{} identifies preservation
failures, preservation alone cannot guarantee successful
editing, as near-identical outputs may preserve the source
without fulfilling the instruction. We therefore complement
\methodname{} with VLM-based instruction-following and
visual-quality scores to curate training pairs that are
both faithful to the source and compliant with the
requested transformation.

\noindent\textbf{Preservation-guided data filtering.}
For each candidate triplet $x=(V_s,c,V_e)$, we use a
VLM to assess instruction adherence ($S_{\text{inst}}(x)$)
and visual quality ($S_{\text{qual}}(x)$), while
\methodname{} evaluates source preservation
($S_{\text{pres}}(x)$).
Rather than thresholding an aggregated score, we enforce
separate criteria, as failure in any dimension indicates
a training pair unsuitable for SFT.
A candidate is retained only if all criteria are satisfied:
$
\mathbb{I}_{\text{keep}}(x) =
\prod_{m\in\{\text{inst},\text{qual},\text{pres}\}}
\mathbb{I}[S_m(x)\geq\gamma_m^\tau],
$
where $\gamma_m^\tau$ denotes the threshold for criterion
$m$ under editing regime $\tau$ (Fig.~\ref{fig:method}d).
The preservation criterion uses the task-dependent
combination of regional pixel exclusiveness
$S_{\text{pix}}$ and 4D spatiotemporal consistency
$S_{\text{4D}}$ defined in Sec.~\ref{sec:preservation_score}. Filtering thresholds and data statistics are detailed
in Appendix~\ref{app:filtering_details}.

\subsection{Preservation-Guided Reinforcement Fine-Tuning}
\label{sec:rl}

Reinforcement fine-tuning (RFT) enables direct optimization
of video editors using reward feedback on generated outputs.
However, existing VLM-based rewards primarily assess
instruction adherence and visual quality, encouraging
models to execute the requested transformation without
explicitly evaluating source preservation. Consequently,
optimizing these rewards may introduce unintended changes
to scene structure and motion, even when the editing
instruction is successfully fulfilled. RFT implementation details are provided in
Appendix~\ref{app:rft_training}. {}{}

\noindent\textbf{Preservation-aware reward balancing.}
We focus our RFT experiments on global style editing,
where appearance changes are permitted throughout the
video while underlying geometry and motion should remain
consistent. Accordingly, we directly optimize our 4D
preservation score $S_{\text{4D}}$ alongside the VLM-based
instruction-following score $S_{\text{inst}}$ through a
weighted additive reward during online group-relative
policy optimization:
$
R(x) = w_{\text{inst}} S_{\text{inst}}(x)
     + w_{\text{4D}} S_{\text{4D}}(x),
$
where $x=(V_s,c,V_e)$ and the weights balance instruction
adherence and spatiotemporal preservation (Fig.~\ref{fig:method}d).
Optimizing preservation alone may favor near-identity
edits that fail to execute the instruction, whereas
instruction-only optimization may introduce unintended
structural and motion changes. Balancing both objectives
encourages faithful style transformations while preserving
source geometry and motion.

\section{Experiments}
\label{sec:experiments}

\begin{table}[t]
\centering
\caption{
\textbf{Evaluation of \methodname{} against existing metrics.}
AUROC for preservation failure detection and Spearman
correlation ($\rho$) with human judgments across local
and global edits.
\textbf{Bold}: best; \underline{underline}: second best
among automatic metrics.
}
\label{tab:preservation_eval}
\vspace{-10pt}
\scriptsize
\setlength{\tabcolsep}{4pt}

\begin{tabular*}{\columnwidth}{@{\extracolsep{\fill}}lccccc@{}}
\toprule
& \multicolumn{3}{c}{AUROC $\uparrow$}
& \multicolumn{2}{c}{Spearman $\rho$ $\uparrow$} \\
\cmidrule(lr){2-4}
\cmidrule(lr){5-6}
Metric & Overall & Local & Global & Local & Global \\
\midrule

\sectionrow{6}{\textit{Appearance-based}}
SSIM
& 0.640 & 0.630 & 0.660 & 0.11 & 0.34 \\

Masked SSIM
& N/A & \underline{0.811} & N/A
& \underline{0.375} & N/A \\

DINO
& 0.610 & 0.620 & 0.690 & 0.08 & 0.23 \\

\midrule
\sectionrow{6}{\textit{VLM-based}}
Gemini-3.1
& \underline{0.816} & 0.797 & \underline{0.735}
& 0.30 & 0.32 \\

VEFX-32B
& 0.768 & 0.750 & 0.680
& 0.30 & 0.28 \\

Qwen3.8-27B
& 0.773 & 0.790 & 0.656
& 0.34 & 0.21 \\

\midrule
\sectionrow{6}{\textit{Ours}}
\textbf{\methodname{}}
& \textbf{0.835} & \textbf{0.826} & \textbf{0.739}
& \textbf{0.40} & \textbf{0.42} \\

\midrule
Human (LOO)
& 0.806 & 0.782 & 0.648
& 0.40 & 0.36 \\

\bottomrule
\end{tabular*}
\vspace{-15pt}
\end{table}

We evaluate \methodname{} in three settings.
\textbf{(1) Preservation evaluation} (Sec.~\ref{sec:metric_eval})
compares our score with VLM and perceptual metrics for alignment
with human judgments across edit types.
\textbf{(2) Data curation} (Sec.~\ref{sec:filtering_results})
tests whether filtering synthetic training pairs improves SFT
across video editors.
\textbf{(3) Reinforcement fine-tuning} (Sec.~\ref{sec:rl_results})
tests whether our preservation reward improves source fidelity
when combined with instruction-following rewards.

\begin{table*}[t]
\centering
\caption{
\textbf{Main results on instruction-based video editing.}
We compare existing editors with Kiwi-Edit and JoyAI-Video-Edit
fine-tuned on 200K \methodname{}-filtered Goku pairs, with an
unfiltered baseline for Kiwi-Edit.
Parentheses show relative changes from each base model.
Arrows indicate the preferred direction.
\textbf{Bold} and \underline{underline} mark the best and
second-best unrounded scores, respectively.
}
\vspace{-10pt}
\label{tab:main_results}

\resizebox{\textwidth}{!}{%
\begin{tabular}{@{}l ccccc ccccc ccc@{}}
\toprule

\multirow{2}{*}{Method}
& \multicolumn{5}{c}{\textit{FiVE-Bench}}
& \multicolumn{5}{c}{\textit{IVEBench}}
& \multicolumn{3}{c}{\textit{OpenVE-Bench}} \\

\cmidrule(lr){2-6}
\cmidrule(lr){7-11}
\cmidrule(lr){12-14}

& Acc.$\uparrow$
& Struct.$\downarrow$
& PSNR-U$\uparrow$
& LPIPS-U$\downarrow$
& SSIM-U$\uparrow$
& Instr.$\uparrow$
& Content$\uparrow$
& Motion$\uparrow$
& Subject$\uparrow$
& BG$\uparrow$
& Instr.$\uparrow$
& Fidelity$\uparrow$
& Quality$\uparrow$ \\

\midrule

\sectionrow{14}{Existing video editing models}

VACE-14B~\citep{vace}
& 12.5 & \underline{27.6} & 21.3 & 164.3 & \textbf{79.2}
& 2.31 & 3.79 & 0.42 & 0.95 & 0.96
& 1.61 & 1.52 & 1.50 \\

OmniVideo2~\citep{Yang2026OmniVideo2S}
& 70.3 & 83.6 & 14.3 & 284.9 & 51.1
& 3.57 & 3.97 & 0.43 & 0.95 & \underline{0.96}
& 2.29 & 1.90 & 2.02 \\

InsViE~\citep{wu2025insvie}
& 16.0 & 57.7 & 19.5 & 185.7 & 65.1
& 2.63 & 3.77 & 0.43 & 0.94 & 0.96
& 1.45 & 1.34 & 1.32 \\

Lucy-Edit~\citep{decart2025lucyedit}
& 35.0 & 28.0 & 22.2 & \underline{102.7} & 72.4
& 2.68 & 3.86 & 0.42 & 0.94 & 0.95
& 2.03 & 1.59 & 1.68 \\

Editto~\citep{bai2026scaling}
& 34.0 & 100.2 & 12.2 & 360.7 & 45.6
& 3.35 & 3.65 & 0.42 & \underline{0.95} & 0.96
& 2.07 & 1.81 & 1.90 \\

\midrule

\sectionrow{14}{Kiwi-Edit trained with}

Kiwi-Edit~\cite{Kiwi-Edit2026}
& 53.5 & 46.2 & 18.2 & 177.4 & 61.2
& 3.27 & 4.01 & 0.48 & 0.95 & 0.96
& \underline{3.42} & \underline{2.88} & \textbf{2.93} \\

+ Raw Goku~\cite{liang2026goku}
& 42.4 & 29.4 & \underline{22.9} & 107.3 & 75.3
& 2.97 & 3.95 & \underline{0.49} & 0.94 & 0.96
& 2.88 & 2.42 & 2.43 \\

+ \textbf{\methodname{}-filtered Goku}
& \makecell{58.2\\[-1pt]\scriptsize(+8.8\%)}
& \makecell{\textbf{27.4}\\[-1pt]\scriptsize(-40.7\%)}
& \makecell{\textbf{23.1}\\[-1pt]\scriptsize(+26.9\%)}
& \makecell{\textbf{99.9}\\[-1pt]\scriptsize(-43.7\%)}
& \makecell{77.1\\[-1pt]\scriptsize(+26.0\%)}
& \makecell{3.36\\[-1pt]\scriptsize(+2.7\%)}
& \makecell{\underline{4.06}\\[-1pt]\scriptsize(+1.2\%)}
& \makecell{\textbf{0.49}\\[-1pt]\scriptsize(+1.2\%)}
& \makecell{\textbf{0.97}\\[-1pt]\scriptsize(+1.9\%)}
& \makecell{\textbf{0.99}\\[-1pt]\scriptsize(+2.7\%)}
& \makecell{\textbf{3.55}\\[-1pt]\scriptsize(+3.8\%)}
& \makecell{\textbf{2.92}\\[-1pt]\scriptsize(+1.4\%)}
& \makecell{\underline{2.76}\\[-1pt]\scriptsize(-5.8\%)} \\

\midrule

\sectionrow{14}{JoyAI-Video-Edit trained with}

JoyAI-Video-Edit~\cite{xiao2026joyai}
& \underline{70.5} & 29.0 & 20.6 & 113.1 & 72.8
& \underline{3.67} & 4.05
& 0.43 & 0.93 & 0.95
& 3.26 & 2.48 & 2.45 \\

+ \textbf{\methodname{}-filtered Goku}
& \makecell{\textbf{71.8}\\[-1pt]\scriptsize(+1.8\%)}
& \makecell{27.7\\[-1pt]\scriptsize(-4.5\%)}
& \makecell{22.5\\[-1pt]\scriptsize(+9.2\%)}
& \makecell{105.7\\[-1pt]\scriptsize(-6.5\%)}
& \makecell{\underline{77.5}\\[-1pt]\scriptsize(+6.5\%)}
& \makecell{\textbf{3.71}\\[-1pt]\scriptsize(+0.9\%)}
& \makecell{\textbf{4.07}\\[-1pt]\scriptsize(+0.3\%)}
& \makecell{\underline{0.49}\\[-1pt]\scriptsize(+13.5\%)}
& \makecell{0.93\\[-1pt]\scriptsize(+0.2\%)}
& \makecell{0.96\\[-1pt]\scriptsize(+0.8\%)}
& \makecell{3.35\\[-1pt]\scriptsize(+2.8\%)}
& \makecell{2.52\\[-1pt]\scriptsize(+1.6\%)}
& \makecell{2.56\\[-1pt]\scriptsize(+4.5\%)} \\

\bottomrule
\end{tabular}%
}

\vspace{-7pt}
\end{table*}

\begin{figure*}[t]
\centering
\noindent
\begin{minipage}[t]{0.45\textwidth}
\vspace{0pt}
\centering

\captionof{table}{
\textbf{Effectiveness of \methodname{} for RFT.}
Comparison with alternative VLM rewards on Kiwi-Edit.
\textbf{Bold}: best.
}
\label{tab:rl_results}
\vspace{-10pt}

\footnotesize
\setlength{\tabcolsep}{2pt}
\renewcommand{\arraystretch}{1.08}
\begin{tabular*}{\linewidth}{@{\extracolsep{\fill}}lccccc@{}}
\toprule

& \multicolumn{1}{c}{\textit{Instruction}}
& \multicolumn{4}{c}{\textit{Source Preservation}} \\
\cmidrule(lr){2-2}
\cmidrule(lr){3-6}

Method
& IF$\uparrow$
& SD$\downarrow$
& MA$\uparrow$
& MF$\uparrow$
& SF$\uparrow$ \\

\midrule

\sectionrow{6}{\textit{Base Model}}

Kiwi-Edit~\cite{Kiwi-Edit2026}
& \textbf{3.89} & 85.48 & -2.54 & 0.82 & 0.88 \\

\midrule

\sectionrow{6}{\textit{Alternative VLM Rewards}}

+ Qwen3-VL-8B~\cite{bai2025qwen3}
& {3.72} & 58.01 & -2.21 & 0.83 & 0.89 \\

+ VEFX-4B~\cite{gao2026vefx}
& 3.74 & 56.40 & -2.24 & 0.83 & 0.90 \\

\midrule

\sectionrow{6}{
\textit{Preservation-Guided RFT with \methodname{}}
}

+ \textbf{\methodname{}}
& 3.74 & \textbf{43.57} & \textbf{-2.03} & \textbf{0.84} & \textbf{0.92} \\

\bottomrule
\end{tabular*}
\end{minipage}\hfill%
\begin{minipage}[t]{0.5\textwidth}
\vspace{0pt}
\centering

\includegraphics[width=\linewidth]{
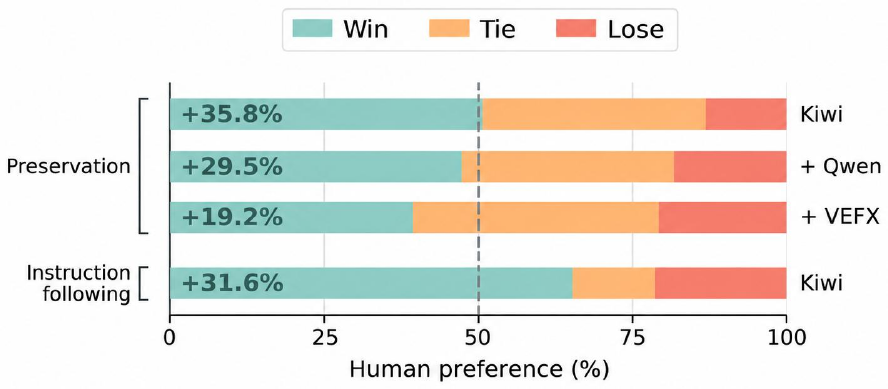
}

\vspace{-10pt}
\captionof{figure}{
\textbf{Human evaluation of preservation-guided RFT.}
Net preference margins (win rate minus loss rate) for
\methodname{}-guided RFT over Kiwi-Edit and VLM-reward baselines.
}
\label{fig:rft_human}

\end{minipage}
\vspace{-15pt}
\end{figure*}

\subsection{Alignment with Human Judgments}
\label{sec:metric_eval}

\noindent\textbf{Evaluation protocol.}
We collect human judgments on approximately 2,000
edited videos spanning local and global edits.
Each video is evaluated by three annotators on a
five-point scale for source preservation.
We report AUROC against binary labels derived from
the mean ratings of three annotators (threshold 3.5)
and Spearman correlation with their mean ratings.
Human agreement is evaluated using a leave-one-rater-out (LOO)
protocol. Further details are provided in
Appendix~\ref{app:human_eval}.
\begin{figure*}[t]
    \centering
    \includegraphics[width=\textwidth]{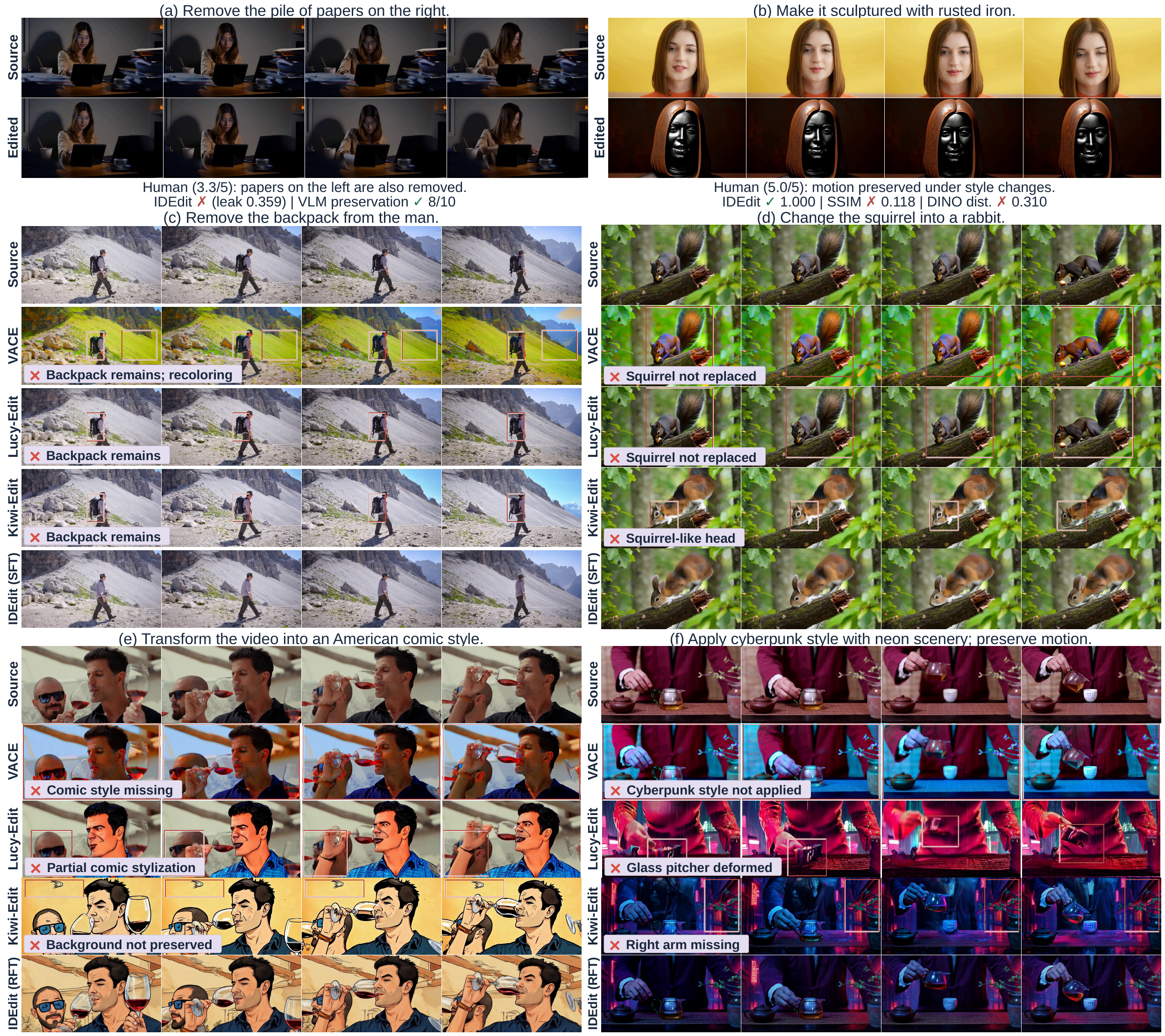}
    \vspace{-23pt}
    \caption{
    \textbf{Qualitative results of \methodname{}.}
(a,b) \methodname{} detects unintended deletions missed by VLMs
and credits valid appearance changes penalized by pixel-based metrics.
(c,d) \methodname{}-filtered SFT improves object removal and replacement.
(e,f) Preservation-guided RFT better preserves source content and
structure during style transfer. 
Additional examples appear in
Appendix~\ref{app:qualitative}.
    }
    \label{fig:qualitative}
    \vspace{-18pt}
\end{figure*}

\noindent\textbf{Quantitative results on preservation evaluation.}
Table~\ref{tab:preservation_eval} compares \methodname{}
with existing preservation metrics against human judgments.
\methodname{} achieves the highest AUROC among automatic
metrics across all editing regimes, reaching 0.835 overall
compared with 0.816 for the strongest VLM baseline.
It also achieves the strongest Spearman correlations
on both local (0.40) and global (0.42) edits.
While masked SSIM provides a strong local baseline,
\methodname{} further improves preservation failure detection.
Masked SSIM is inapplicable to global edits, where the
preservation mask is empty.
Human AUROC serves as a reference rather than an upper
bound, as discrete ratings introduce frequent ties.
These results highlight the effectiveness of task-aware
regional and spatiotemporal preservation signals.

\noindent\textbf{Qualitative results.}
In Fig.~\ref{fig:qualitative}(a), a VLM overlooks an unintended object deletion that
\methodname{} detects. In Fig.~\ref{fig:qualitative}(b), pixel-based metrics penalize a valid change, while \methodname{} recognizes that the edit
preserves structure and motion.

\subsection{Preservation-Guided Data Curation}
\label{sec:filtering_results}
\noindent\textbf{Evaluation protocol.}
We evaluate whether filtered training pairs with \methodname{}
(Sec.~\ref{sec:filtering}) improves video editing after supervised fine-tuning. To isolate the effect of filtering, we randomly sample 200K pairs from
the full Goku dataset~\cite{liang2026goku} and 200K from its
\methodname{}-filtered subset. We fine-tune Kiwi-Edit~\cite{Kiwi-Edit2026}
on each sample with the same initialization, hyperparameters, and
number of training steps.
We also fine-tune JoyAI-Video-Edit~\cite{xiao2026joyai} on 200K filtered
pairs to test whether the gains extend to a second editor.
Table~\ref{tab:main_results} compares these models with existing editors
on FiVE-Bench~\cite{li2025five} for editing accuracy, structure, and
unedited-region preservation, IVEBench~\cite{chen2026ivebench} for
instruction following and content and motion fidelity, and
OpenVE-Bench~\cite{he2025openve} for instruction compliance,
source fidelity, and visual quality. 
Training details are provided in
Appendix~\ref{app:sft_training}.

\noindent\textbf{Quantitative results on data curation.}
Table~\ref{tab:main_results} evaluates \methodname{}-guided
data curation across Kiwi-Edit and JoyAI-Video-Edit.
Training Kiwi-Edit on additional raw Goku pairs improves
low-level similarity but degrades editing accuracy
(53.5 to 42.4) and instruction following, suggesting
that more training data does not necessarily provide
better editing supervision.
In contrast, under the same training budget,
\methodname{}-filtered data improves editing accuracy
from 42.4 to 58.2 (+37.3\%) while reducing LPIPS-U
from 107.3 to 99.9 and improving instruction following
from 2.967 to 3.360.
Fine-tuning JoyAI-Video-Edit on filtered data also
improves editing accuracy from 70.5 to 71.8 and
motion fidelity from 0.430 to 0.488 (+13.5\%),
while maintaining strong instruction adherence.
These results suggest that preservation-aware curation
provides more reliable supervision for executing
intended transformations without introducing
unintended source modifications.
Although OpenVE quality for Kiwi-Edit remains below
the base model (2.76 vs.\ 2.93), it improves over
raw-data fine-tuning (2.43).

\noindent\textbf{Qualitative results.}
In Fig.~\ref{fig:qualitative}(c,d), existing editors leave the
original object in place or only partially replace it.
Kiwi-Edit trained on \methodname{}-filtered data completes both
edits while preserving the surrounding scene. These examples
suggest that preservation-aware curation helps the editor learn
both what to change and what to retain.

\begin{table*}[t]
\centering
\caption{
\textbf{Ablation of preservation scorers for data curation.}
We compare \methodname{} against VLM-based preservation
scorers using 30K Goku training pairs on FIVE~\cite{li2025five}  bench.
\textbf{Bold}: best; \underline{underline}: second best.
}
\vspace{-10pt}
\label{tab:scorer_ablation}

\resizebox{\textwidth}{!}{%
\begin{tabular}{@{}l ccccc cccc cc@{}}
\toprule

\multirow{2}{*}{Method}
& \multicolumn{5}{c}{\textit{Instruction Following}}
& \multicolumn{4}{c}{\textit{Editing Preservation}}
& \multicolumn{2}{c}{\textit{CLIP Similarity}} \\

\cmidrule(lr){2-6}
\cmidrule(lr){7-10}
\cmidrule(lr){11-12}

& Acc.$\uparrow$
& Y/N$\uparrow$
& MC$\uparrow$
& Union$\uparrow$
& Inter.$\uparrow$
& Struct.$\downarrow$
& PSNR-U$\uparrow$
& LPIPS-U$\downarrow$
& SSIM-U$\uparrow$
& Target$\uparrow$
& Edit$\uparrow$ \\

\midrule

Kiwi-Edit~\cite{Kiwi-Edit2026}
& 0.535 & 0.432 & 0.637 & 0.659 & 0.411
& 46.2 & 18.2 & 177.4 & 61.2
& \underline{26.1} & \textbf{20.8} \\

\midrule

+ No Preservation
& {0.538} & \textbf{0.451}
& 0.628 & 0.644 & 0.428
& 42.8 & 18.8 & 183.3 & 63.4
& 25.8 & 20.3 \\

+ Qwen3.8-27B~\cite{qwen38}
& 0.543 & 0.437
& {0.643} & 0.665 & 0.425
& 35.2 & 20.1 & 139.0 & 70.1
& 25.9 & 20.4 \\

+ VEFX-32B~\cite{gao2026vefx}
& \underline{0.556} & \underline{0.448}
& \underline{0.659} & \underline{0.672} & \textbf{0.445}
& \underline{32.7} & \underline{20.5}
& \underline{121.4} & \underline{73.6}
& \textbf{26.2} & \underline{20.5} \\

+ \textbf{\methodname{}-filtered Goku}
& \textbf{0.564} & 0.436
& \textbf{0.690}
& \textbf{0.699}
& \underline{0.431}
& \textbf{29.6}
& \textbf{21.3}
& \textbf{114.0}
& \textbf{75.5}
& \underline{26.1}
& 20.1 \\

\bottomrule
\end{tabular}%
}
\vspace{-17pt}
\end{table*}
\begin{table}[t]
\centering
\caption{
\textbf{Effect of 4D preservation in RFT.}
We compare geometry-only, motion-only, and full 4D rewards
with the same 75/25 preservation/instruction weighting.
\textbf{Bold} and \underline{underline} indicate the best
and second-best values, respectively.
}
\vspace{-10pt}
\label{tab:3d4d_rl}
\scriptsize
\setlength{\tabcolsep}{3.5pt}
\renewcommand{\arraystretch}{1.08}

\begin{tabular*}{\columnwidth}{@{\extracolsep{\fill}}lccccc@{}}
\toprule
& \multicolumn{1}{c}{\textit{Instruction}}
& \multicolumn{4}{c}{\textit{Source Preservation}} \\
\cmidrule(lr){2-2}
\cmidrule(lr){3-6}
Method
& IF$\uparrow$
& SD$\downarrow$
& MA$\uparrow$
& MF$\uparrow$
& SF$\uparrow$ \\
\midrule

\sectionrow{6}{\textit{Base Model}}
Kiwi-Edit~\cite{Kiwi-Edit2026}
& \underline{3.89} & 85.48 & -2.54 & \underline{0.82} & 0.88 \\
\midrule

\sectionrow{6}{\textit{Preservation-Guided RFT}}
+ RFT (3D Only)
& 3.69 & \underline{49.32} & -2.18 & \textbf{0.84} & \underline{0.91} \\
+ RFT (Motion Only)
& \textbf{4.00} & 58.17 & \underline{-2.11} & 0.83 & 0.90 \\
+ RFT (\textbf{\methodname{} 4D})
& 3.74 & \textbf{43.57} & \textbf{-2.03} & \textbf{0.84} & \textbf{0.92} \\

\bottomrule
\end{tabular*}
\vspace{-17pt}
\end{table}
\subsection{Preservation-Guided Reinforcement Fine-Tuning}
\label{sec:rl_results}

\noindent\textbf{Evaluation protocol.}
We evaluate \methodname{} for online RFT of
Kiwi-Edit~\cite{Kiwi-Edit2026}, training for 200 steps
with 8 rollouts per prompt.
We compare our balanced preservation/instruction reward
(75/25) against VLM-based rewards from
Qwen3-VL-8B~\cite{qwen38} and
VEFX-4B~\cite{gao2026vefx} under identical
training settings.
All models are evaluated on the same set of global
style editing videos using five metrics:
Instruction Following (IF) from
OpenVE-Bench~\cite{he2025openve},
Structure Distance (SD) from
FiVE-Bench~\cite{li2025five},
Motion Alignment (MA) from V2VBench~\cite{sun2024v2vbench},
and Motion Fidelity (MF) and Semantic Fidelity (SF)
from IVEBench~\cite{chen2026ivebench}.
These metrics assess instruction adherence
and source preservation.
Detailed metric definitions and evaluation protocols
are provided in Appendix~\ref{app:rft_metrics}.

\noindent\textbf{Quantitative results on RFT.}
Table~\ref{tab:rl_results} demonstrates the effectiveness
of \methodname{} in guiding preservation-aware
policy optimization.
Compared with the base Kiwi-Edit model,
\methodname{} reduces structure distance from 85.48
to 43.57 (48.9\%) and improves motion alignment
from $-2.54$ to $-2.03$, motion fidelity from
0.82 to 0.84, and semantic fidelity from 0.88 to 0.92.
While alternative VLM-based rewards also improve
structural preservation, \methodname{} consistently
achieves the strongest performance across all four
preservation metrics, outperforming both Qwen3-VL-8B
and VEFX-4B.
Importantly, these gains are achieved while maintaining
competitive instruction compliance (3.74 versus
3.89 for the base model), suggesting that explicit
geometric and temporal preservation feedback can
improve source fidelity without substantially
suppressing the intended transformations.

\noindent\textbf{Human evaluation.}
We further conduct pairwise human comparisons between
\methodname{}-guided RFT and the base Kiwi-Edit model,
as well as alternative VLM-reward baselines
(Fig.~\ref{fig:rft_human}).
Across 193 judgments per comparison, human evaluators
prefer \methodname{} for source preservation over
Kiwi-Edit, Qwen3-VL-8B, and VEFX-4B RFT,
with net preference margins of 35.8, 29.5, and
19.2 percentage points, respectively.
For instruction following, \methodname{} also
achieves a 31.6-point net preference margin over
the base model.
These results provide complementary human evidence
that preservation-guided RFT improves editing
faithfulness beyond automatic structural and motion
consistency metrics.

\noindent\textbf{Qualitative results.}
Fig.~\ref{fig:qualitative}(e,f) illustrates how preservation-guided RFT
improves global style edits. In (e), Kiwi-Edit applies the edit
but loses background content, while VACE misses the edit and Lucy-Edit
stylizes only the foreground subject. In (f), VACE and Lucy-Edit fail
to produce the requested cyberpunk style, and Kiwi-Edit removes the
man's right arm. Across both examples, \methodname{}-guided RFT applies
the style consistently while better
preserving its structure.
\subsection{Analysis and Ablations}
\label{sec:analysis}

\noindent\textbf{Effect of preservation scorers.}
We investigate whether VLM-based preservation scorers can
replace the explicit preservation signals in \methodname{}
(Table~\ref{tab:scorer_ablation}).
For computational efficiency, we use 30K Goku training pairs
per setting, compared with 200K in our main experiments.
While VLM-based filtering improves source preservation,
\methodname{} achieves the best results across all four
preservation metrics, reducing structure distance from
32.7 to 29.6 and LPIPS-U from 121.4 to 114.0 compared
with the strongest VLM baseline.
The model trained on \methodname{}-filtered data also achieves
the highest overall editing accuracy (0.564), multiple-choice
accuracy (0.690), and union score (0.699).
These results suggest that explicit preservation signals improve
source fidelity while maintaining strong instruction following.

\noindent\textbf{Effect of 4D preservation in RFT.}
To examine the contribution of geometry and motion to source preservation,
we train Kiwi-Edit with each reward component individually and with both
components, fixing the preservation and instruction weights at 0.75 and
0.25, respectively (Table~\ref{tab:3d4d_rl}).
The geometry-only and motion-only rewards improve different
aspects of source preservation, while their combination
yields better structural and motion consistency. Adding motion supervision to the geometry-only reward further
reduces structure distance from 49.32 to 43.57. Conversely, adding
geometry supervision to the motion-only reward improves motion alignment
from $-2.11$ to $-2.03$. These results suggest that geometry and motion
provide complementary supervision for preserving the source video
through an edit. 

\section{Conclusion}
We introduced \methodname{}, a task-aware preservation score for
instruction-based video editing. Combining regional pixel exclusiveness
with 4D spatiotemporal consistency, \methodname{} detects unintended
changes outside the edit target and assesses geometry and motion
consistency under appearance changes. Its scores correlate more closely
with human preservation judgments than VLM and perceptual scores do.
Filtering training pairs with \methodname{} improves editing accuracy
and source fidelity across two editors. In reinforcement fine-tuning,
the combined reward improves structure preservation and motion alignment
over either component alone.

{
    \small
    \bibliographystyle{ieeenat_fullname}
    \bibliography{main}
}

\clearpage
\appendix
\setcounter{page}{1}

\makeatletter
\renewcommand*{\theHsection}{app.\Alph{section}}
\renewcommand*{\theHsubsection}{app.\Alph{section}.\arabic{subsection}}
\makeatother

\section*{Appendix}

\section{Implementation Details}
\label{app:implementation}

\subsection{Regional Pixel Exclusiveness}
\label{app:pixel_implementation}

\noindent\textbf{Instruction-grounded edit localization:}
Given a source video $V_s$, an edited video $V_e$, and
an editing instruction $c$, we first use a VLM to identify
the intended editing target. The VLM receives the middle
frames of the source and edited videos, resized such that
the longer side does not exceed 1024 pixels. Using
deterministic decoding (temperature $0$), it predicts
the editing type, target object description, and bounding
box. For object addition, localization is performed on
the edited video; otherwise, we use the source video.
If the initial localization fails to return a valid
bounding box, we retry using an alternative VLM.

\noindent\textbf{SAM3 segmentation and instance selection:}
We use SAM3~\cite{carion2025sam3segmentconcepts}
(\texttt{facebook/sam3}, BF16) to obtain frame-wise
edit masks. On the keyframe, SAM3 is prompted with
the VLM-generated target description, using a detection
threshold of $0.2$ and a mask threshold of $0.5$.
If text-prompted detection fails, we retry with the
VLM-predicted bounding box. When multiple instances
are detected, we prioritize candidates overlapping
the observed change prior, followed by consistency
with the VLM bounding box and the SAM3 confidence
score. If the selected mask insufficiently covers
the change prior, we augment it with the prior.

For subsequent frames, we perform frame-wise SAM3
detection and associate instances with the keyframe
target using bounding-box consistency. If detection
fails, we retry using the keyframe mask's bounding
box as a spatial prompt. If no valid instance is
recovered, we use the change prior as the edit mask
for that frame.

\noindent\textbf{Frame and mask preprocessing:}
We evaluate up to the first 81 consecutive frames
of each video without temporal subsampling, truncating
source and edited videos to a common length.
Edited frames are resized to the source resolution.
To tolerate segmentation inaccuracies at object
boundaries, SAM3 masks are first dilated with a
$15\times15$ elliptical kernel at the original
resolution, downsampled by a factor of two using
nearest-neighbor interpolation, and further dilated
using a $9\times9$ square kernel at half resolution.

\noindent\textbf{Binary change-map construction:}
For each corresponding frame pair, we compute the
channel-averaged squared RGB difference, with pixel
intensities normalized to $[0,1]$:
\begin{equation}
E_t(p)=\frac{1}{3}\sum_{k\in\{R,G,B\}}
\left(V_{s,k}^{(t)}(p)-V_{e,k}^{(t)}(p)\right)^2.
\end{equation}
We smooth the resulting error map with an $11\times11$
Gaussian kernel ($\sigma=2$) and downsample it by
a factor of two using area interpolation to obtain
$D_t$.

We identify significant changes using a fixed
MSE threshold:
\begin{equation}
\tau = 0.0012,
\qquad
C_t(p)=\mathbb{I}[D_t(p)>\tau].
\label{eq:app_change_map}
\end{equation}
The threshold corresponds approximately to the
94th percentile of the overall pixel-error
distribution. We additionally evaluate threshold
sensitivity in Appendix~\ref{app:metric_ablation}.
No additional morphological cleanup is applied
to the binary change map.

\noindent\textbf{Relative editing leakage:}
Let $\widetilde{\Omega}_{\mathrm{edit}}^{(t)}$
denote the dilated edit mask at half resolution.
We measure the fraction of detected changes occurring
outside the intended editing region:
\begin{equation}
\ell_t =
\frac{
\sum_p C_t(p)
\left(1-\widetilde{\Omega}_{\mathrm{edit}}^{(t)}(p)\right)
}{
\sum_p C_t(p)
}.
\label{eq:app_relative_leakage}
\end{equation}
We average the frame-wise leakage ratios to obtain
$L_{\mathrm{leak}}$ and define regional pixel
exclusiveness as
\begin{equation}
S_{\mathrm{pix}}=1-L_{\mathrm{leak}}.
\end{equation}
This change-normalized formulation measures the
spatial exclusiveness of the intended edit, rather
than directly penalizing the magnitude of legitimate
changes within the editing region.

\subsection{Geometry and Motion Consistency}
\label{app:geometry_motion_implementation}

\noindent\textbf{Spatial geometric consistency:}
We use the frozen Depth Anything 3 (DA3)
~\cite{lin2025depth} to estimate
monocular depth maps independently for the source and
edited videos' edited regions. We uniformly sample up to 12
corresponding frames from each video and process
each frame independently at a resolution of 336.

To compare relative scene geometry without requiring
metric-scale depth alignment, we compute Spearman
rank correlation between the source and edited depth
maps. For each frame, we exclude pixels classified as
sky by either depth prediction and pixels with
non-finite depth values. Frames with fewer than 200
valid pixels are skipped. When more than 20,000 valid
pixels remain, we uniformly subsample 20,000 pixels
for efficient correlation computation. Frames with
degenerate depth predictions are also excluded.

Let $\mathcal{P}_t$ denote the valid depth pixels.
We restrict the comparison to the intended
editing region:
\begin{equation}
\mathcal{P}_t^{\mathrm{edit}} =
\{p \in \mathcal{P}_t :
\Omega_{\mathrm{edit}}^{(t)}(p)=1\}.
\end{equation} We compute
\begin{equation}
\rho_t =
\rho_{\mathrm{Spearman}}
\left(
D_s^{(t)}(\mathcal{P}_t^{\mathrm{edit}}),
D_e^{(t)}(\mathcal{P}_t^{\mathrm{edit}})
\right).
\end{equation}
The video-level geometric preservation score is the
mean frame-wise correlation mapped to $[0,1]$:
\begin{equation}
S_{\mathrm{3D}} =
\frac{1}{2}
\left(
1+\frac{1}{|\mathcal{T}_{\mathrm{valid}}|}
\sum_{t\in\mathcal{T}_{\mathrm{valid}}}\rho_t
\right).
\label{eq:app_depth_score}
\end{equation}

\noindent\textbf{Temporal motion consistency:}
We estimate dense optical flow using the pretrained
RAFT-Small model~\cite{teed2020raft}, implemented in
\texttt{torchvision} with its default pretrained
weights. We use 12 RAFT iterations and retain the
final flow prediction. Input frames are resized to
a height of 224 pixels, with the width scaled to
preserve the aspect ratio and rounded to a multiple
of eight. Both dimensions are at least 128 pixels,
and input intensities are normalized to $[-1,1]$.

We sample video frames at a temporal stride of 10
and compute flow between successive sampled frames.
For an 81-frame video, the sampled frame indices are
$1,11,21,\ldots,81$ (1-based indexing), producing
eight flow pairs. Optical flow is estimated separately
for the source and edited videos.

For each sampled frame pair, we measure motion
direction agreement using pixel-wise cosine
similarity:
\begin{equation}
s_t(p) =
\frac{
\langle F_s^{(t)}(p),F_e^{(t)}(p)\rangle
}{
\|F_s^{(t)}(p)\|_2
\|F_e^{(t)}(p)\|_2 + 10^{-6}
},
\quad p\in\mathcal{P}_t^{\mathrm{edit}}.
\end{equation}
We evaluate pixels whose source flow magnitude exceeds
$0.5$ pixels, excluding nearly static regions.
Cosine similarities are clipped to $[-1,1]$ and
averaged over valid pixels and sampled temporal pairs.
The resulting motion preservation score is
\begin{equation}
S_{\mathrm{flow}} =
\frac{
\operatorname{mean}_{t,p}\,s_t(p)+1}{2}.
\label{eq:app_flow_score}
\end{equation}
A frame pair with no valid source-motion pixels
receives a zero score.

\noindent\textbf{Combined preservation score:}
Finally, we combine geometric and motion consistency
with equal weights:
\begin{equation}
S_{\mathrm{4D}} =
0.5\,S_{\mathrm{3D}}
+0.5\,S_{\mathrm{flow}}.
\label{eq:app_4d_score}
\end{equation}
Depth rank correlation captures relative spatial
structure, while optical flow similarity measures
motion direction consistency. Together, these
signals provide an efficient proxy for spatiotemporal
preservation without explicit dynamic 3D
reconstruction.

\subsection{Task-Dependent Preservation Scoring}
\label{app:score_implementation}

\noindent\textbf{Edit-type classification and preservation requirements:}
Different editing instructions impose different
requirements on source preservation. We use
Qwen3.8-27B~\cite{qwen38} to classify
editing instructions according to whether the
intended transformation modifies object identity,
local visual attributes, or global appearance.
This distinction determines which properties of
the source video should remain unchanged.

For object-level edits, including addition, removal,
and replacement, the target object's identity or
existence may change substantially. We therefore
prioritize preserving unrelated regions while
allowing the intended transformation within the
editing mask. For local attribute edits, such as
changing an object's color or material, the specified
visual attributes may change, but the object's
underlying geometry and motion should remain
consistent. For global appearance or style edits,
changes may affect the entire frame, making
pixel-level preservation inappropriate, while
scene structure and motion should remain unchanged.

\noindent\textbf{Task-dependent score weighting:}
We combine regional pixel exclusiveness
$S_{\mathrm{pix}}$ and geometry--motion consistency
$S_{\mathrm{4D}}$ using task-dependent weights:
\begin{equation}
S_{\mathrm{pres}}(V_s,V_e,c)
=
\alpha_{\mathrm{pix}}S_{\mathrm{pix}}(V_s,V_e)
+
\alpha_{\mathrm{4D}}S_{\mathrm{4D}}(V_s,V_e),
\end{equation}
Object-level edits include object addition,
removal, and replacement. We assign
task-dependent preservation weights as follows:

\begin{equation}
(\alpha_{\mathrm{pix}},\alpha_{\mathrm{4D}})=
\begin{cases}
(1,0), & \text{object-level edits},\\
(0.5,0.5), & \text{local attribute edits},\\
(0,1), & \text{global style edits}.
\end{cases}
\label{eq:app_task_weights}
\end{equation}

This formulation relaxes constraints on properties
that are intentionally modified while retaining
preservation requirements for properties expected
to remain invariant.

\noindent\textbf{Preservation-guided data filtering:}
During SFT data curation, we combine the
task-dependent preservation score with independent
instruction-following and visual-quality scores.
Rather than aggregating the three criteria into
a single scalar, we retain a source--instruction--edit
triplet only when all criteria satisfy their
corresponding thresholds:
\begin{equation}
I_{\mathrm{keep}}(x)
=
\prod_{m\in\{\mathrm{inst},\mathrm{qual},\mathrm{pres}\}}
\mathbb{I}
\left[S_m(x)\geq\gamma_m^\tau\right],
\end{equation}
where $x=(V_s,c,V_e)$ and $\tau$ denotes the
predicted editing regime. This prevents strong
preservation scores from compensating for
unsuccessful instruction execution, or vice versa.
The filtering thresholds, retained data
distributions, and sampling procedures are
detailed in Appendix~\ref{app:filtering_details}.

\noindent\textbf{Preservation-guided reinforcement fine-tuning:}
Our RFT experiments focus on global style
transformations, for which preservation is
measured using $S_{\mathrm{4D}}$. We combine this
signal with instruction-following feedback:
\begin{equation}
R(x)
=
0.75\,S_{\mathrm{4D}}(x)
+
0.25\,S_{\mathrm{inst}}(x).
\end{equation}
Joint optimization encourages the editor to
execute the requested transformation while
maintaining source geometry and motion.
Additional RFT implementation details and
reward-weighting analysis are provided in
Appendix~\ref{app:rft_training} and
Appendix~\ref{app:reward_weighting}, respectively.

\section{Human Evaluation and Metric Validation}
\label{app:human_eval}

\subsection{Human Annotation Protocol}
\label{app:annotation_protocol}

\noindent\textbf{Annotator recruitment and assignment:}
We recruited six annotators through Upwork, selecting
workers with relevant experience in visual content
evaluation and annotation. Annotation tasks were
distributed among the annotators, with each video
independently evaluated by three annotators.
Annotators were compensated through mutually agreed
contracts on Upwork and instructed not to discuss
individual samples or ratings with one another.

\noindent\textbf{Annotator calibration:}
Before the main evaluation, we conducted four rounds
of calibration using 100 example videos in total.
The authors established reference ratings through
internal discussion and provided annotators with
reference scores, corresponding justifications,
and explanations of common annotation errors.
Annotators reviewed discrepancies between their
assessments and the reference evaluations to develop
a consistent interpretation of the scoring criteria.
These calibration examples were separate from the
main evaluation set.

\noindent\textbf{Evaluation procedure:}
We randomly sampled approximately 2,000 edited videos
from the editing pipeline,
covering five local editing categories and global
style transformations.
Samples were
organized into batches of 200 videos, with edit types
shuffled within each batch and no repeated videos
across batches. Each video was independently evaluated
by three annotators using a browser-based interface
displaying the source video, edited video, and
corresponding editing instruction. Annotators could
replay videos as needed.

\noindent\textbf{Annotation criteria:}
Each video was scored on four dimensions using
a five-point rating scale:

\begin{itemize}
    \item \textbf{Instruction following (Q1):}
    Whether the requested transformation was
    successfully executed. For object replacement,
    both removal of the original object and
    introduction of the replacement were required.
    For camera edits, the requested movement
    direction also had to be satisfied.

    \item \textbf{Source preservation (Q2):}
    Whether properties not targeted by the
    instruction remained unchanged, including
    object identity, scene layout, geometry,
    and actions. Appearance or pixel changes
    explicitly required by the instruction were
    not considered preservation failures.

    \item \textbf{Edited-video quality (Q3):}
    The visual quality of the edited video,
    including artifacts, warping, and temporal
    flickering, assessed at normal playback speed.

    \item \textbf{Source-video quality (Q4):}
    The visual quality of the original video,
    evaluated independently of editing success
    and edited-video quality.
\end{itemize}

Annotators were instructed to score all four
dimensions independently. In particular, poor
source quality did not automatically lower the
instruction-following, preservation, or
edited-video quality ratings. Similarly,
unsuccessful editing did not affect the
source-video quality rating.

\noindent\textbf{Annotation quality control:}
Annotators were required to provide a specific
written justification for every evaluated video,
addressing all four criteria. Justifications
identified the requested transformation, preserved
content, and any observed failures or artifacts.
A consistent rubric and worked examples were
provided across annotation rounds. Playback or
decoding failures were reported separately rather
than treated as editing failures. Annotators
completed their evaluations independently,
and disagreements were retained rather than
resolved through consensus.

\begin{figure*}[!t]
\centering

\begin{minipage}[t]{0.495\textwidth}
    \centering
    \includegraphics[
        width=0.8\linewidth,
        keepaspectratio
    ]{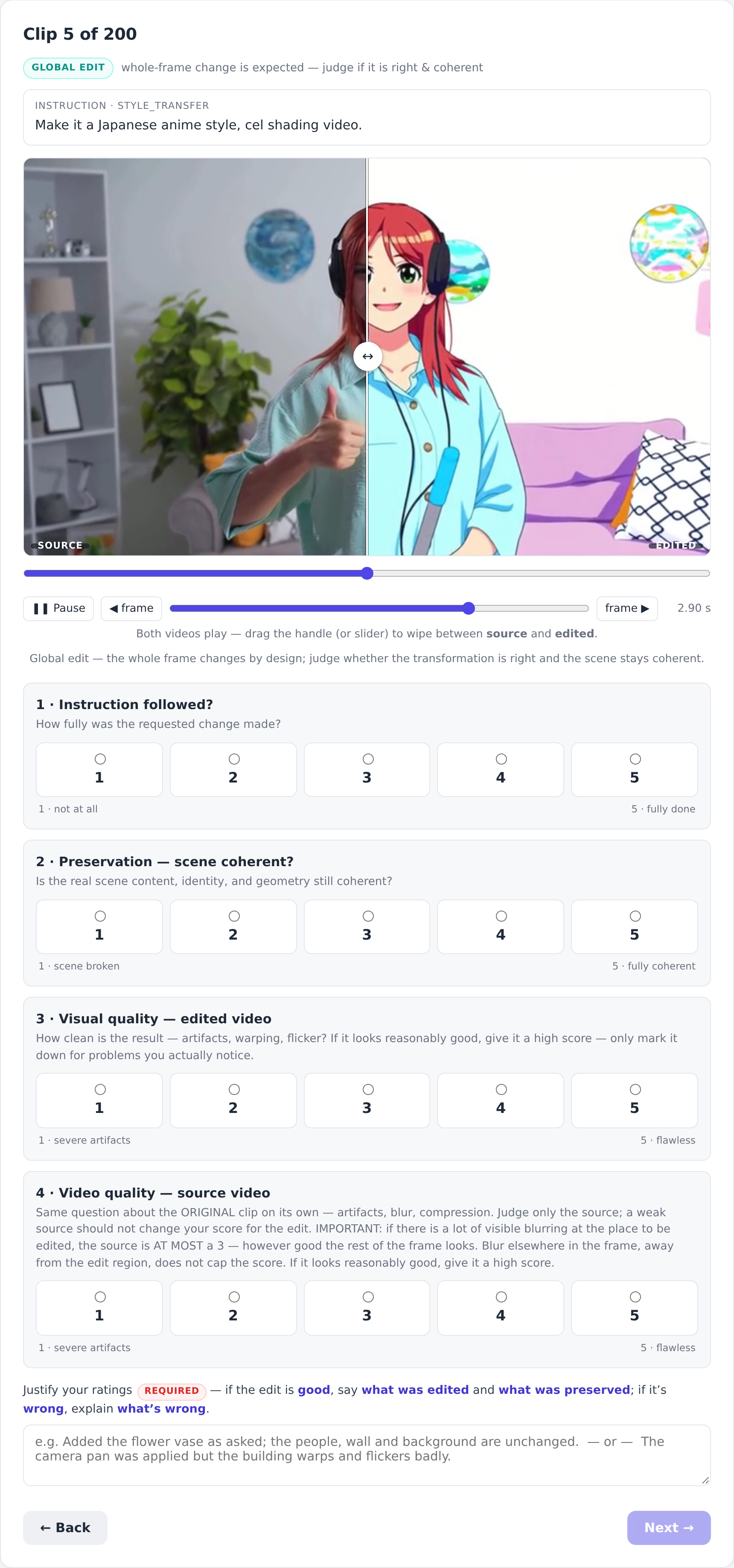}

    \vspace{3pt}
    {\small (a) Global editing interface}
\end{minipage}
\hfill
\begin{minipage}[t]{0.495\textwidth}
    \centering
    \includegraphics[
        width=0.8\linewidth,
        keepaspectratio
    ]{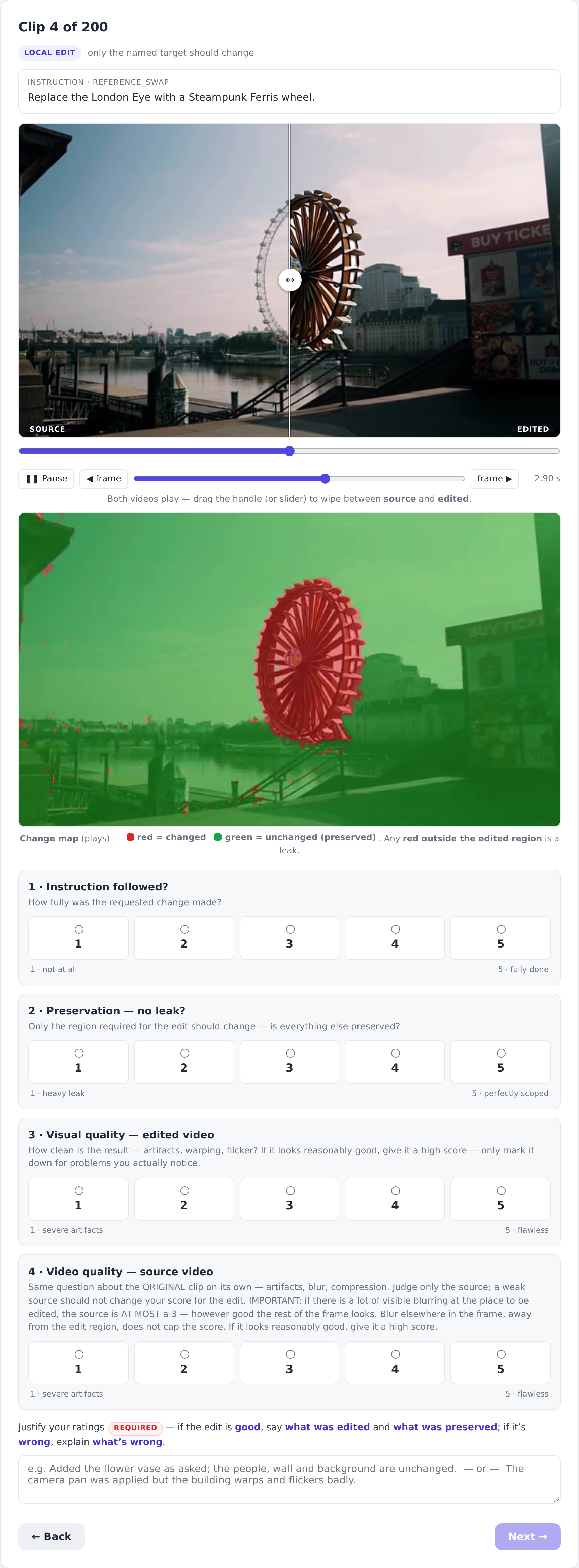}

    \vspace{3pt}
    {\small (b) Local editing interface}
\end{minipage}

\caption{
\textbf{Human annotation interfaces.}
(a) Global-edit interface with synchronized source--edit
comparison, playback controls, and five-point ratings.
(b) Local-edit interface with an additional change-map
visualization (red: changed; green: unchanged).
Both interfaces require written justifications.
}
\label{fig:annotation_interface}
\end{figure*}

\noindent\textbf{Annotation interface and visual assistance:}
Figure~\ref{fig:annotation_interface} shows the
annotation guidelines and interfaces used in our
human evaluation. The interface presents synchronized
source and edited videos with interactive comparison,
frame navigation, and replay controls.

During annotator calibration, we found that
visualizing frame-level differences helped annotators
more consistently identify subtle unintended changes.
We therefore provided an additional change-map
visualization for local edits, highlighting changed
and unchanged regions. This visualization assists
in locating potential changes rather than providing
a predicted preservation score or ground-truth label.
Annotators independently determine whether the
observed changes are permitted by the editing
instruction. For global edits, where appearance
changes are expected throughout the frame,
evaluation focuses on preserving scene content,
identity, geometry, and motion.

\noindent\textbf{Effect of the change-map aid:}
To examine whether the change-map visualization biases
human judgments toward pixel-based metrics, three
annotators re-rated 200 randomly sampled local-edit
videos without the aid, keeping the remaining protocol
unchanged. As shown in Table~\ref{tab:changemap_control},
91.2\% of individual ratings matched exactly and
99.8\% differed by at most one point. The binary
preservation label changed for only 1 video (0.5\%)
at threshold 3.5 and 6 videos (3.0\%) at threshold 4.5.
Annotation took approximately $3\times$ longer
without the visualization, suggesting that the aid
primarily improves annotation efficiency.

\begin{table}[t]
\centering
\caption{
\textbf{Effect of the change-map aid.}
Agreement between original and unaided preservation
ratings on 200 local-edit videos (600 ratings).
Label changes use the three-rater mean.
Brackets denote 95\% Wilson CIs.
}
\label{tab:changemap_control}
\small
\setlength{\tabcolsep}{3pt}
\renewcommand{\arraystretch}{1.08}
\begin{tabular*}{\columnwidth}{
@{\extracolsep{\fill}}lcc@{}}
\toprule
Measure & Count & Rate \\
\midrule
Exact agreement
& 547/600 & 91.2\% \\
Within $\pm1$
& 599/600 & 99.8\% \\
\midrule
Label change ($\tau=3.5$)
& 1/200 & 0.5\% [0.1, 2.8] \\
Label change ($\tau=4.5$)
& 6/200 & 3.0\% [1.4, 6.4] \\
\bottomrule
\end{tabular*}
\vspace{-2mm}
\end{table}

\begin{figure*}[t]
\centering

\includegraphics[
    width=0.6\textwidth,
    keepaspectratio
]{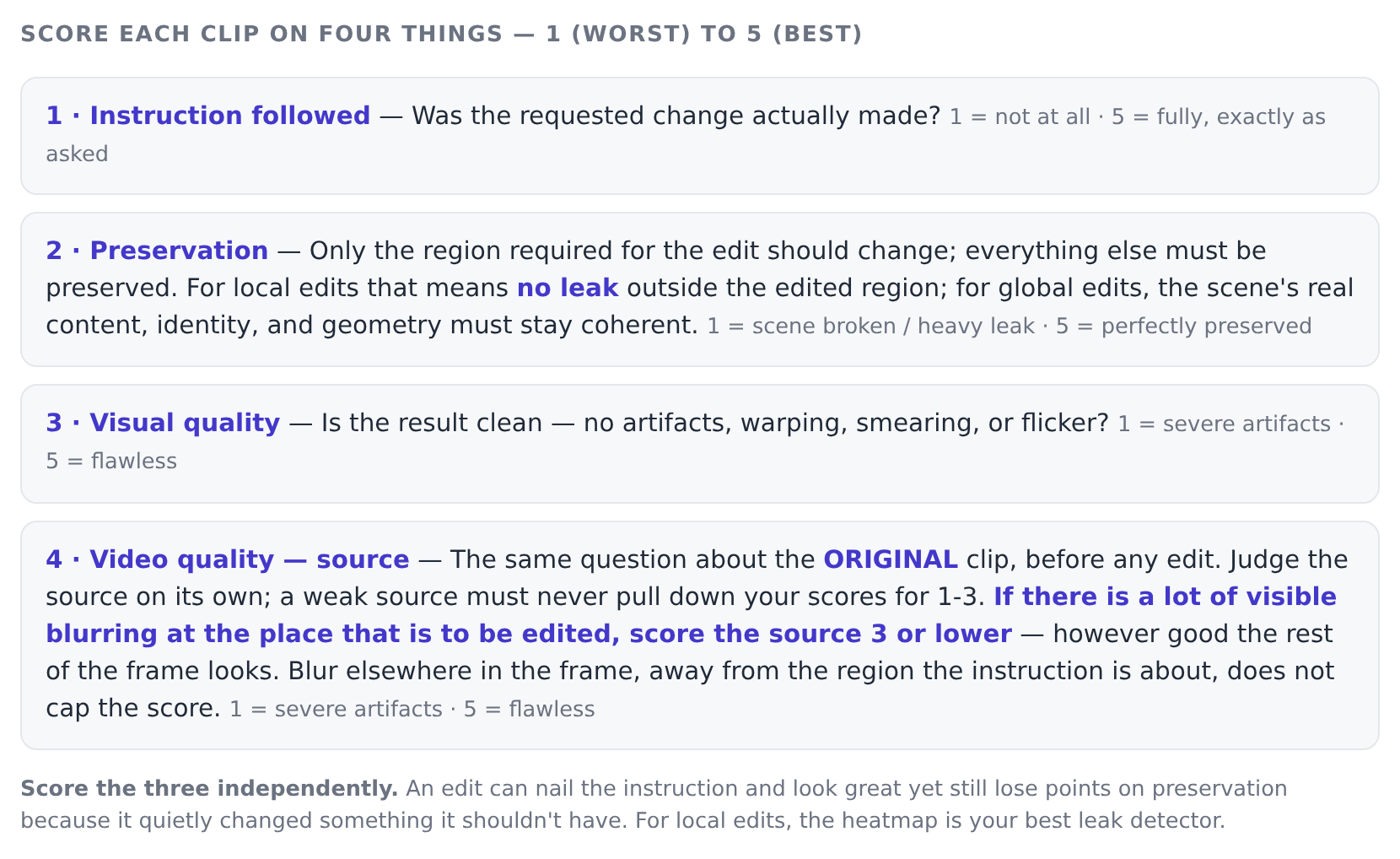}

\caption{
\textbf{Human annotation guidelines.}
Annotators independently evaluate four dimensions
on a five-point scale: instruction following,
source preservation, edited-video quality, and
source-video quality. The guidelines distinguish
intended appearance transformations from
unintended content changes.
}
\label{fig:annotation_guidelines}
\end{figure*}

\subsection{AUROC and Correlation Evaluation}
\label{app:metric_protocol}

\noindent\textbf{Evaluation dataset:}
We evaluate preservation metrics on 2,000 edited
videos randomly sampled from our video editing
pipeline. Approximately 72\% of the samples are
local edits, including object addition (15.4\%),
reference-guided addition (17.6\%),
reference-guided replacement (16.6\%),
object removal (8.7\%), and object swapping or
attribute alteration (13.6\%). The remaining
28\% consist of global style transformations.
All percentages are relative to the full dataset
and may not sum exactly due to rounding.

Each video is independently rated by three
annotators on a five-point scale, following
Appendix~\ref{app:annotation_protocol}.
We use the source preservation rating (Q2)
as the human reference for metric evaluation.
No additional samples are excluded from the
reported evaluation.

\noindent\textbf{Human reference and binary labels:}
Let $r_{i,j}$ denote the preservation rating
assigned to video $i$ by annotator $j$.
We aggregate the three ratings using their
arithmetic mean:
\begin{equation}
\bar{r}_i = \frac{1}{3}
\sum_{j=1}^{3} r_{i,j}.
\end{equation}
For AUROC evaluation, we construct binary
preservation labels as
\begin{equation}
y_i = \mathbb{I}[\bar{r}_i \geq 3.5],
\end{equation}
where $y_i=1$ indicates successful preservation
and $y_i=0$ indicates a preservation failure.
Under this threshold, approximately 91\% of
samples are positive, including 91\% of local
edits and 92\% of global edits.

\noindent\textbf{Automatic metric evaluation:}
All metric predictions are oriented such that
higher values indicate better preservation.
Similarity-based metrics, including SSIM, are
used directly, while distance-based metrics
such as LPIPS and DINO distance are negated.
Regional pixel exclusiveness is oriented as
$S_{\mathrm{pix}}=1-L_{\mathrm{leak}}$.
The 4D consistency and VLM-based preservation
scores are also used in their
preservation-oriented directions.

We compute AUROC using
\texttt{sklearn.metrics.roc\_auc\_score}.
We additionally measure rank agreement with
human judgments using Spearman correlation
between metric predictions and the continuous
three-rater mean preservation scores.
Tied observations are assigned average ranks.
We report results separately for local and
global edits, as well as on the pooled dataset.

\noindent\textbf{Human leave-one-rater-out agreement:}
We assess human agreement using a
leave-one-rater-out (LOO) protocol. For each
held-out annotator position $j$, we compute
the reference score from the other two ratings:
\begin{equation}
\bar{r}_{i,-j}
=
\frac{1}{2}\sum_{k\neq j}r_{i,k}.
\end{equation}
For AUROC, the held-out annotator's five-point
rating serves as the prediction score, while
the reference label is defined as
\begin{equation}
y_{i,-j}
=
\mathbb{I}[\bar{r}_{i,-j}\geq3.5].
\end{equation}
For Spearman correlation, we compare the
held-out rating with the continuous mean
of the remaining two ratings. We repeat the
procedure for all three annotator positions
and average the resulting evaluation scores.

\noindent\textbf{Matched LOO comparison:}
To provide a matched human reference,
we additionally evaluate automatic metrics
against the same two-rater reference scores.
For each held-out position, an automatic
metric is evaluated using the corresponding
two-rater reference labels and scores.
The three results are then averaged.
This protocol allows automatic metrics and
individual human raters to be compared under
identical reference judgments, while the
standard three-rater evaluation remains
our primary metric evaluation setting.

\subsection{Statistical Reliability}
\label{app:metric_statistics}

\noindent\textbf{Inter-annotator agreement:}
We evaluate annotation reliability using two
complementary agreement measures on the five-point
rating scale. Pairwise $\pm1$ agreement measures
the proportion of annotator pairs whose ratings
differ by at most one point. All-three $\pm1$
agreement measures the proportion of videos for
which the maximum difference among the three
ratings is at most one point.

Table~\ref{tab:human_agreement} reports agreement
across all four annotation dimensions.
For source preservation (Q2), pairwise agreement
reaches 0.840 overall, with higher agreement on
local edits (0.893) than on global style edits
(0.703). This indicates greater disagreement
among annotators when evaluating preservation
under substantial appearance transformations.

\begin{table*}[t]
\centering
\caption{
\textbf{Inter-annotator agreement.}
Pairwise $\pm1$ agreement is the fraction of
annotator pairs whose ratings differ by at most
one point. All-three agreement requires the
maximum rating difference among the three
annotators to be at most one.
Brackets indicate 95\% confidence intervals
for pairwise agreement.
}
\label{tab:human_agreement}
\small
\setlength{\tabcolsep}{6pt}
\begin{tabular}{@{}llcc@{}}
\toprule
Criterion & Subset
& Pairwise $\pm1$ agreement [95\% CI]
& All-three $\pm1$ agreement \\
\midrule
\multirow{3}{*}{Q1: Instruction following}
& All    & 0.825 [0.810, 0.839] & 0.730 \\
& Local  & 0.824 [0.807, 0.841] & 0.726 \\
& Global & 0.828 [0.802, 0.856] & 0.740 \\
\midrule
\multirow{3}{*}{Q2: Source preservation}
& All    & 0.840 [0.828, 0.853] & 0.777 \\
& Local  & 0.893 [0.880, 0.906] & 0.810 \\
& Global & 0.703 [0.674, 0.733] & 0.691 \\
\midrule
\multirow{3}{*}{Q3: Edited-video quality}
& All    & 0.891 [0.881, 0.902] & 0.806 \\
& Local  & 0.927 [0.915, 0.939] & 0.867 \\
& Global & 0.800 [0.773, 0.826] & 0.749 \\
\midrule
\multirow{3}{*}{Q4: Source-video quality}
& All    & 0.946 [0.937, 0.955] & 0.899 \\
& Local  & 0.931 [0.921, 0.942] & 0.869 \\
& Global & 0.983 [0.973, 0.992] & 0.975 \\
\bottomrule
\end{tabular}
\end{table*}

\noindent\textbf{Bootstrap evaluation protocol:}
We estimate statistical uncertainty using paired
bootstrap resampling with $B=2{,}000$ repetitions
and a fixed random seed of $0$. For each resample,
IDEdit and the compared baseline are evaluated on
the same sampled examples, and their AUROC difference
is recorded. We report the observed difference and
its 95\% bootstrap confidence interval.

For matched leave-one-rater-out (LOO) evaluation,
we construct a binary reference label for each
held-out rater using the mean preservation rating
of the remaining two raters. We compute AUROC
separately for each of the three held-out positions
within each bootstrap resample and average the
three AUROC values.

\noindent\textbf{Statistical uncertainty at the
main evaluation threshold:}
Our main evaluation uses a human preservation
threshold of 3.5, under which approximately
91\% of samples are labeled positive.
This substantial class imbalance leaves
relatively few preservation failures,
limiting the precision of AUROC comparisons.
Paired bootstrap analysis indicates that
some improvements over competing metrics
are not statistically distinguishable
from zero at this threshold.
We therefore interpret the differences
in Table~1 as point-estimate improvements
rather than claiming significance for
every comparison.

\noindent\textbf{Sensitivity to a stricter
preservation criterion:}
We additionally evaluate metric performance
using a stricter threshold of 4.5 on the
three-annotator mean preservation rating.
This setting distinguishes highly faithful
edits from those with moderate or poor
preservation.

At this threshold, the positive rate decreases
to 59\% overall, including 67\% for local
edits and 38\% for global style edits.
We evaluate the AUROC differences between
IDEdit and competing metrics using paired
bootstrap confidence intervals, resampling
the same evaluation samples for both methods.

Table~\ref{tab:bootstrap_45} reports the
observed AUROC differences and their 95\%
confidence intervals. IDEdit achieves
positive differences over all evaluated
baselines across applicable settings, with
the reported confidence intervals excluding
zero. In particular, IDEdit improves local
AUROC over masked SSIM by 0.028
(95\% CI: [0.020, 0.036]), indicating
that its benefit is not solely explained
by the availability of an editing mask.

These results complement our main evaluation
by showing that IDEdit retains strong
preservation discrimination under a stricter
human-rating criterion.

\begin{table*}[t]
\centering
\caption{
\textbf{Paired AUROC differences under a stricter
human preservation threshold of 4.5.}
We report IDEdit minus each baseline, with
95\% paired bootstrap confidence intervals.
Positive differences indicate better
preservation discrimination by IDEdit.
Masked SSIM is evaluated only on local edits.
}
\label{tab:bootstrap_45}
\small
\setlength{\tabcolsep}{5pt}
\begin{tabular}{@{}lccc@{}}
\toprule
IDEdit $-$ Baseline
& Overall & Local & Global \\
\midrule
Gemini-3.1 (Pres.)
& +.038 [.005, .075]
& +.039 [.008, .077]
& +.037 [.025, .050] \\
Qwen3.8-27B (Pres.)
& +.049 [.012, .134]
& +.051 [.003, .090]
& +.042 [.021, .063] \\
VEFX-32B (EE)
& +.053 [.024, .083]
& +.062 [.024, .100]
& +.033 [.009, .050] \\
SSIM
& +.136 [.106, .166]
& +.153 [.113, .191]
& +.154 [.089, .216] \\
Masked SSIM
& --
& +.028 [.020, .036]
& -- \\
LPIPS
& +.140 [.110, .171]
& +.161 [.119, .201]
& +.088 [.036, .138] \\
DINO
& +.162 [.129, .193]
& +.175 [.130, .216]
& +.087 [.024, .139] \\
\bottomrule
\end{tabular}
\end{table*}

\subsection{Preservation Metric Ablations}
\label{app:metric_ablation}

\noindent\textbf{Regional preservation scoring:}
We investigate the contribution of the relative
editing leakage formulation on local edits.
We compare $S_{pix}$ against conventional similarity
metrics and alternative regional scoring methods,
using the same edit masks for all region-aware
approaches.

As shown in Table~\ref{tab:regional_scorer_ablation},
relative $S_{pix}$ achieves the highest AUROC
(0.817) and Spearman correlation (0.393)
among the evaluated regional scorers.
Compared with absolute leakage, relative
normalization improves AUROC by 0.120 and
Spearman correlation by 0.160.
It also slightly outperforms masked SSIM
(0.811 AUROC, 0.375 correlation), suggesting
that change-normalized leakage provides
additional preservation information beyond
spatial masking alone.

\begin{table}[t]
\centering
\caption{
\textbf{Ablation of regional preservation scoring.}
All region-aware methods use the same edit masks.
AUROC is computed on local edits using a human
preservation threshold of 3.5.
}
\label{tab:regional_scorer_ablation}
\small
\begin{tabular}{@{}lcc@{}}
\toprule
Scorer & AUROC $\uparrow$ & Spearman $\rho\uparrow$ \\
\midrule
SSIM               & 0.630 & 0.110 \\
Masked SSIM        & 0.811 & 0.375 \\
Masked LPIPS       & 0.802 & 0.361 \\
Masked MSE         & 0.752 & 0.349 \\
Absolute Leakage   & 0.697 & 0.233 \\
\textbf{$S_{pix}$ (Ours)}
                   & \textbf{0.817} & \textbf{0.393} \\
\bottomrule
\end{tabular}
\end{table}

\noindent\textbf{Geometry and motion components:}
We evaluate depth rank correlation and optical flow
similarity independently on global style edits to
examine their respective contributions to source
preservation. As shown in
Table~\ref{tab:geometry_motion_ablation}, depth
consistency provides a stronger individual signal
than optical flow. Combining the two components
improves AUROC from 0.708 (depth only) and 0.672
(flow only) to 0.739, while Spearman correlation
increases to 0.420. These results suggest that
geometric and motion consistency provide
complementary preservation cues.

\begin{table}[t]
\centering
\caption{
\textbf{Ablation of geometry and motion signals
on global style edits.}
AUROC uses a human preservation threshold of 3.5.
}
\label{tab:geometry_motion_ablation}
\small
\begin{tabular}{@{}lcc@{}}
\toprule
Scorer & AUROC $\uparrow$ & Spearman $\rho\uparrow$ \\
\midrule
Depth rank correlation & 0.708 & 0.411 \\
Optical flow cosine     & 0.672 & 0.397 \\
\textbf{Depth + Flow (IDEdit)}
                        & \textbf{0.739} & \textbf{0.420} \\
\bottomrule
\end{tabular}
\end{table}

\noindent\textbf{Task-dependent preservation weighting:}
We further investigate whether adapting preservation
constraints to editing instructions is more effective
than using fixed scoring weights. We compare our
task-dependent strategy with pixel-only, 4D-only,
and uniform combinations of the two signals.

As shown in Table~\ref{tab:task_weight_ablation},
task-dependent scoring achieves higher overall AUROC
than uniform weighting (0.835 vs.\ 0.741) and
4D-only scoring (0.835 vs.\ 0.589).
On local edits, it also improves over pixel-only
scoring (0.826 vs.\ 0.817), although the difference
is relatively small. For global style edits,
task-dependent IDEdit is equivalent to the 4D-only
score by construction, as the regional pixel
constraint is disabled.

These results support selecting preservation
constraints according to the intended editing
operation instead of applying identical weights
to all tasks.

\begin{table}[t]
\centering
\caption{
\textbf{Ablation of task-dependent preservation weights.}
Pixel-only scoring is not applicable to global
style edits, where no unchanged spatial region
is defined. AUROC uses the human preservation
threshold of 3.5.
}
\label{tab:task_weight_ablation}
\small
\begin{tabular}{@{}lccc@{}}
\toprule
Scoring strategy
& Overall $\uparrow$
& Local $\uparrow$
& Global $\uparrow$ \\
\midrule
Pixel only       & N/A   & 0.817 & N/A \\
4D only          & 0.589 & 0.551 & 0.739 \\
Uniform 0.5/0.5  & 0.741 & 0.746 & 0.685 \\
\textbf{Task-dependent IDEdit}
                & \textbf{0.835}
                & \textbf{0.826}
                & \textbf{0.739} \\
\bottomrule
\end{tabular}
\end{table}

\noindent\textbf{Sensitivity to the change-map threshold:}
Finally, we examine the sensitivity of the full
task-dependent IDEdit pipeline to the MSE threshold
used to identify changed pixels. Our default
threshold of $0.0012$ approximately corresponds to
the 94th percentile of the overall pixel-error
distribution. We vary the threshold while keeping
the remaining scoring components and task-dependent
weights unchanged.

Table~\ref{tab:change_threshold_ablation} shows that
local AUROC ranges from 0.810 to 0.826, while
Spearman correlation varies from 0.391 to 0.402.
The default threshold achieves the highest AUROC,
while a slightly lower threshold achieves marginally
higher correlation. This indicates that the method
maintains comparable preservation evaluation
performance under moderate variations in the
change-detection threshold.

\begin{table}[t]
\centering
\caption{
\textbf{Sensitivity to the fixed MSE threshold.}
All experiments use the full task-dependent IDEdit
scoring pipeline. AUROC is measured on local edits
using a human preservation threshold of 3.5.
}
\label{tab:change_threshold_ablation}
\small
\begin{tabular}{@{}ccc@{}}
\toprule
MSE threshold
& AUROC $\uparrow$
& Spearman $\rho\uparrow$ \\
\midrule
0.0010 & 0.815 & \textbf{0.402} \\
\textbf{0.0012 (Ours)}
       & \textbf{0.826} & 0.400 \\
0.0015 & 0.810 & 0.391 \\
\bottomrule
\end{tabular}
\end{table}

\section{Data Filtering and SFT Details}
\label{app:sft_details}

\subsection{Filtering Criteria and Data Statistics}
\label{app:filtering_details}

\noindent\textbf{Data curation pipeline:}
We construct preservation-aware supervised fine-tuning
(SFT) data from the Goku video editing dataset~\cite{liang2026goku},
which contains source videos, editing instructions,
and corresponding edited videos.
Our initial candidate pool consists of 1,333,216
video editing triplets across six editing tasks.
To select reliable supervision, we evaluate each
candidate along four criteria: instruction following,
source preservation, edited-video quality, and
source-video quality.

\noindent\textbf{Filtering criteria:}
We apply the four filtering criteria in sequence.
First, we retain candidates with an instruction-following
score of at least 8 on the VLM rating scale.
Second, we evaluate source preservation using the
task-dependent IDEdit score described in
Appendix~\ref{app:score_implementation}.
We apply different preservation thresholds
according to the editing regime:
\begin{equation}
S_{\mathrm{pres}}(x) >
\begin{cases}
0.7, & \text{local edits},\\
0.8, & \text{global style edits}.
\end{cases}
\label{eq:app_sft_pres_threshold}
\end{equation}
For local edits, IDEdit evaluates spatial leakage
and, when applicable, geometry--motion consistency.
For global style edits, preservation is assessed
using the 4D consistency score, since appearance
changes are permitted throughout the frame.

Third, we retain candidates with an edited-video
quality score of at least 8. Finally, we apply an
additional source-video quality threshold of 8
to exclude low-quality input videos. The three
non-preservation criteria are evaluated using
VLM-based ratings. By applying independent
acceptance criteria, we avoid retaining samples
that perform well on one dimension but fail
another.

\noindent\textbf{Data retention statistics:}
Table~\ref{tab:filter_stats} reports the cumulative
retention statistics recorded by our filtering
pipeline. Of the initial 1,333,216 candidates,
1,320,773 were successfully scored. The initial
processing logs record 178 held-out samples and
12,265 VLM evaluation failures. After the
instruction-following filter, 658,362 candidates
remain. Preservation filtering reduces this
number to 297,282, followed by 285,141 after
edited-video quality filtering and 229,919 after
source-video quality filtering.

\begin{table}[t]
\centering
\caption{
\textbf{Data retention statistics for SFT curation.}
Intermediate counts are taken from pipeline logs.
The final eligible pool is taken from the
authoritative dataset manifest. Retention rates
are relative to the initial candidate pool.
}
\label{tab:filter_stats}
\small
\setlength{\tabcolsep}{5pt}
\begin{tabular}{@{}lrr@{}}
\toprule
Filtering stage & Remaining & Retention \\
\midrule
Initial Goku candidates
    & 1,333,216 & 100.0\% \\
Successfully scored
    & 1,320,773 & 99.1\% \\
Instruction following $\geq 8$
    & 658,362 & 49.4\% \\
+ IDEdit preservation
    & 297,282 & 22.3\% \\
+ Edited-video quality $\geq 8$
    & 285,141 & 21.4\% \\
+ Source-video quality $\geq 8$
    & 229,919 & 17.2\% \\
\midrule
Final eligible pool (manifest)
    & \textbf{229,919} & \textbf{17.2\%} \\
\bottomrule
\end{tabular}
\end{table}

\noindent\textbf{Final training subset:}
For our main SFT experiments, we randomly sample
200,000 pairs from the finalized filtered pool.
For the unfiltered baseline, we separately sample
200,000 pairs from the original Goku dataset.
Both subsets are used with a fixed training-data
budget to assess the effect of preservation-aware
data curation.

\subsection{SFT Training Configuration}
\label{app:sft_training}

\noindent\textbf{Model architectures and optimization:}
We evaluate IDEdit-guided data curation on two video
editing architectures: Kiwi-Edit~\cite{Kiwi-Edit2026}
and JoyAI-Video-Edit~\cite{xiao2026joyai}.
The detailed training configurations are summarized
in Table~\ref{tab:sft_training_config}.

For Kiwi-Edit, we initialize from its stage-3 checkpoint,
consisting of a Wan2.2-TI2V-5B diffusion transformer (DiT)
and a Qwen2.5-VL-3B multimodal language model.
We fully fine-tune the DiT backbone, query tokens,
connector, and VAE-conditioning components, while
adapting the multimodal language model using LoRA
with rank 64 on its query, key, value, and output
projections. We optimize the flow-matching objective
using the Wan/DiffSynth training pipeline.

For JoyAI-Video-Edit, we initialize from the
16.3B-parameter \texttt{dit\_0811} checkpoint,
distilled for two-step inference using DMD,
together with a frozen MiMo-VL-7B model.
We fine-tune only the image and text attention
projections using LoRA with rank 16 and scaling
factor 32, resulting in approximately 31.5M
trainable parameters (0.19\%).
Training follows the flow-matching objective
with velocity target $v=\epsilon-x_0$,
logit-normal noise-level sampling, and teacher
forcing using ground-truth key--value history.

\begin{table*}[t]
\centering
\caption{
\textbf{SFT training configurations for Kiwi-Edit and
JoyAI-Video-Edit.}
Both models use 200K training pairs, an effective
global batch size of 64, and 3,125 optimizer steps.
Training is conducted on 16 A100-80GB GPUs across
two nodes.
}
\label{tab:sft_training_config}

\small
\setlength{\tabcolsep}{5pt}
\renewcommand{\arraystretch}{1.18}

\begin{tabular}{@{}
p{0.19\textwidth}
p{0.385\textwidth}
p{0.385\textwidth}
@{}}
\toprule
Setting & Kiwi-Edit & JoyAI-Video-Edit \\
\midrule

Base checkpoint
& Stage-3 (Wan2.2-TI2V-5B DiT
  + Qwen2.5-VL-3B)
& \texttt{dit\_0811} (16.3B, two-step DMD)
  + frozen MiMo-VL-7B \\

Training samples
& 200K
& 200K \\

Resolution / frames
& 81 frames; \texttt{max\_pixels}=921,600
& $864\times480$; 57 frames
  (8 latent frames) \\

Training objective
& Flow matching (Wan/DiffSynth)
& Flow matching, $v=\epsilon-x_0$;
  logit-normal noise sampling;
  GT KV teacher forcing \\

Optimizer
& AdamW; weight decay $0.01$
& AdamW; weight decay $0$;
  gradient clipping $1.0$ \\

Learning rate
& $1\times10^{-5}$
& $1\times10^{-5}$ \\

LR scheduler
& 383 micro-step warmup;
  cosine decay to $1\times10^{-6}$
& 100-step linear warmup;
  cosine decay to $1\times10^{-6}$ \\

Per-device batch size
& 1
& 1 \\

Gradient accumulation
& 4
& 4 \\

Global batch size
& 64
& 64 \\

Training duration
& 1 epoch; 3,125 optimizer steps
& 1 epoch; 3,125 optimizer steps \\

Trainable modules
& Full DiT, query tokens, connector,
  VAE conditioning; MLLM LoRA
& Image/text attention LoRA only \\

LoRA configuration
& MLLM: $r=64$; Q/K/V/O projections
& $r=16$, $\alpha=32$;
  image/text attention QKV
  and output projections \\

Trainable parameters
& $\sim$5B DiT + conditioning modules
  + MLLM LoRA
& 31.5M (0.19\%) \\

Hardware / precision
& 16 A100-80GB; BF16;
  DeepSpeed ZeRO-3;
  gradient checkpointing
& 16 A100-80GB; BF16 \\

\bottomrule
\end{tabular}
\end{table*}

\begin{table}[t]
\centering
\caption{
\textbf{Effect of preservation filtering at 200K scale.}
All settings use the same Kiwi-Edit initialization
and training budget. I+Q uses instruction and
quality filtering; IDEdit adds preservation filtering.
}
\label{tab:sft_filter_ablation}
\scriptsize
\setlength{\tabcolsep}{2.5pt}
\renewcommand{\arraystretch}{1.08}

\begin{tabular*}{\columnwidth}{
@{\extracolsep{\fill}}lccccc@{}}
\toprule
Method
& Acc.$\uparrow$
& Struct.$\downarrow$
& PSNR$\uparrow$
& LPIPS$\downarrow$
& SSIM$\uparrow$ \\
\midrule
Raw Goku
& 42.4 & 29.4 & 22.9 & 107.3 & 75.3 \\
I+Q
& 53.1 & 38.7 & 20.6 & 153.5 & 67.9 \\
\textbf{I+Q+IDEdit}
& \textbf{58.2}
& \textbf{27.4}
& \textbf{23.1}
& \textbf{99.9}
& \textbf{77.1} \\
\bottomrule
\end{tabular*}
\vspace{-2mm}
\end{table}

\noindent\textbf{Training budget and controlled comparison:}
For both architectures, we randomly sample 200K
training pairs from the finalized IDEdit-filtered
Goku dataset described in
Appendix~\ref{app:filtering_details}.
Each model is trained for one epoch with an effective
global batch size of 64, corresponding to 3,125
optimizer steps.

To isolate the effect of data curation, our
Kiwi-Edit comparison with unfiltered Goku uses
the same base checkpoint, training objective,
hyperparameters, number of training examples,
and optimization steps. Therefore, the difference
between these two runs lies in the selection
of training pairs rather than training budget.

The two architectures use their respective
fine-tuning strategies: Kiwi-Edit updates the
diffusion backbone and conditioning modules,
whereas JoyAI-Video-Edit employs parameter-efficient
LoRA adaptation.

\subsection{Additional Data Curation Analysis}
\label{app:sft_analysis}

\noindent\textbf{Isolating the contribution of preservation filtering:}
To disentangle the effect of preservation filtering
from instruction-following and visual-quality filtering,
we conduct an additional controlled experiment using
200K Goku training pairs. We compare three data
curation strategies: unfiltered Goku, instruction-
and quality-filtered Goku (I+Q), and our complete
IDEdit-filtered pipeline (I+Q+IDEdit).

All three configurations use the same Kiwi-Edit
initialization, training hyperparameters, data
budget of 200K pairs, and 3,125 optimization steps.
The comparison therefore isolates the contribution
of data selection under a fixed SFT budget.

As shown in Table~\ref{tab:sft_filter_ablation},
instruction and quality filtering alone increases
FiVE-Bench editing accuracy from 42.4\% to 53.1\%,
but worsens source preservation, increasing
structure distance from 29.4 to 38.7 and
unedited-region LPIPS from 107.3 to 153.5.

Adding IDEdit preservation filtering further
improves editing accuracy to 58.2\%, while
substantially reducing structure distance to 27.4
and LPIPS-U to 99.9. Relative to I+Q filtering,
this corresponds to reductions of 29.2\% in
structure distance and 34.9\% in LPIPS-U.
PSNR-U and SSIM-U also improve from 20.6 to
23.1 and from 67.9 to 77.1, respectively.

These results demonstrate that instruction and
quality filtering alone does not guarantee
source preservation. Explicit preservation-aware
data selection provides substantial additional
improvements in structural consistency and
unedited-region fidelity, while maintaining
competitive instruction-following performance.

\section{RFT Implementation and Evaluation}
\label{app:rft_details}

\subsection{RFT Training Configuration}
\label{app:rft_training}

\begin{table*}[t]
\centering
\caption{
\textbf{RFT training configuration.}
We use group-relative policy optimization with
a DiffusionNFT flow-based objective.
}
\label{tab:rl_hparams}
\small
\setlength{\tabcolsep}{6pt}
\renewcommand{\arraystretch}{1.12}
\begin{tabular}{@{}p{0.32\textwidth}p{0.61\textwidth}@{}}
\toprule
Setting & Value \\
\midrule
Base model
& Kiwi-Edit (Wan2.2-TI2V-5B DiT + Qwen2.5-VL-3B) \\
Training data
& 5,600 global style editing instructions \\
Optimization algorithm
& Group-relative advantages + DiffusionNFT objective \\
Training duration
& 200 steps (1 epoch) \\
Rollout group size
& 8 \\
Prompts / rollouts per step
& 28 / 224 \\
Rollout sampler
& 50 steps; CFG 1.0; shift 5.0 \\
Video resolution / length
& $\leq1280\times720$; 81 frames \\
NFT timesteps per sample
& 3 \\
NFT $\beta$
& 1.0 \\
Advantage processing
& Mean-centering; no std normalization;
  $\widetilde{r}=\operatorname{clip}(A/10+0.5,0,1)$ \\
Old-policy synchronization
& Every 4 steps \\
Reference regularization
& Velocity MSE to frozen base;
  $\beta_{\mathrm{KL}}=10^{-4}$ \\
Optimizer
& AdamW; weight decay 0.01; grad-norm clip 1.0 \\
Learning rate / scheduler
& $10^{-3}$; constant \\
Trainable parameters
& DiT LoRA ($r=8$, $\alpha=8$, Q/K/V/O); 11.8M \\
Preservation reward
& $S_{\mathrm{4D}}=0.5S_{\mathrm{3D}}+0.5S_{\mathrm{flow}}$ \\
Instruction reward
& Qwen3-VL-8B; first-frame rating;
  $s\in\{1,2,3,4\}\mapsto(s-1)/3$ \\
Reward weights
& $0.75$ preservation / $0.25$ instruction \\
Hardware / precision
& 4 $\times$ 8 A100-40GB
  (28 policy + 4 reward GPUs); BF16 \\
\bottomrule
\end{tabular}
\end{table*}

\noindent\textbf{Policy initialization and rollout generation:}
We perform online group-relative policy optimization
using a DiffusionNFT objective for flow-based video
generation. We initialize the policy from Kiwi-Edit,
which consists of a Wan2.2-TI2V-5B diffusion transformer
(DiT) and a Qwen2.5-VL-3B multimodal language model.
We train a LoRA adapter on the DiT attention projections
($q,k,v,o$), with rank $r=8$ and scaling factor
$\alpha=8$, resulting in approximately 11.8M trainable
parameters. The adapter is initialized with zero output,
so the initial policy matches the pretrained model.

Our training set contains 5,600 source-video and
instruction pairs for global style editing. At each
optimization step, we sample 28 pairs and generate
$G=8$ edited videos per pair, yielding 224 rollouts.
Rollouts are generated using a 50-step flow sampler
with classifier-free guidance scale 1.0 and shift
parameter 5.0. Each video contains 81 frames at a
maximum spatial resolution of $1280\times720$.

\noindent\textbf{Group-relative advantages:}
For each generated video $i$ in a rollout group,
we compute the scalar reward $R_i$ and its
group-relative advantage:
\begin{equation}
A_i = R_i - \frac{1}{G}\sum_{j=1}^{G}R_j,
\qquad G=8.
\label{eq:rft_advantage}
\end{equation}
We use group mean-centering without
standard-deviation normalization.
Following the DiffusionNFT formulation, the
relative advantages are transformed into bounded
optimality weights:
\begin{equation}
\widetilde{r}_i =
\operatorname{clip}\left(
0.5+\frac{A_i}{10},\,0,\,1
\right).
\label{eq:rft_optimality}
\end{equation}
These weights balance the positive and negative
implicit-policy losses in the DiffusionNFT
objective. We evaluate the training objective
at three sampled noise levels per rollout.
Unlike likelihood-ratio-based policy optimization,
the policy is updated through a flow-based
objective without PPO-style clipping.

We maintain an old-policy adapter that is
synchronized with the current adapter every
four optimization steps. In addition, we apply
reference-policy regularization with coefficient
$\beta_{\mathrm{KL}}=10^{-4}$, implemented as
the squared difference between the predicted
velocity fields of the trainable policy and
the frozen pretrained model. The DiffusionNFT
objective uses $\beta=1.0$.

\noindent\textbf{Preservation-aware reward:}
For each generated edited video $V_e$, conditioned
on the source video $V_s$ and editing instruction
$c$, we compute
\begin{equation}
R(V_s,V_e,c)
=
0.75\,S_{\mathrm{4D}}(V_s,V_e)
+
0.25\,S_{\mathrm{inst}}(V_s,V_e,c).
\label{eq:rft_reward_impl}
\end{equation}
The preservation term is
\begin{equation}
S_{\mathrm{4D}}
=
0.5\,S_{\mathrm{3D}}
+
0.5\,S_{\mathrm{flow}},
\end{equation}
where $S_{\mathrm{3D}}$ measures the mean frame-wise
Spearman correlation between monocular depth
predictions, mapped to $[0,1]$, and
$S_{\mathrm{flow}}$ measures optical-flow direction
consistency. Their implementation details are
provided in Appendix~\ref{app:geometry_motion_implementation}.

Instruction following is evaluated using
Qwen3-VL-8B on the first frame of the generated
video. Its discrete rating
$s\in\{1,2,3,4\}$ is mapped to
$S_{\mathrm{inst}}=(s-1)/3$.
Both reward components are bounded in $[0,1]$.
All reward models remain frozen throughout
policy optimization.

\noindent\textbf{Alternative preservation rewards:}
For the Qwen3-VL-8B and VEFX-4B baselines,
we replace $S_{\mathrm{4D}}$ with the
corresponding VLM-based preservation score,
while keeping the instruction-following reward,
reward weights (75\% preservation and 25\%
instruction following), and all training
configurations unchanged.
This controlled comparison isolates the effect
of the preservation reward.

\noindent\textbf{Optimization and hardware:}
We train for 200 optimization steps, corresponding
to one epoch over 5,600 instructions. We use AdamW
with a constant learning rate of $10^{-3}$,
weight decay $0.01$, and gradient-norm clipping
at $1.0$.

Training uses 4 nodes, each equipped with eight
A100-40GB GPUs. On each node, seven GPUs are
allocated to policy training and one GPU to
reward evaluation, for a total of 28 training
GPUs and 4 reward GPUs. Training uses BF16
precision.

\subsection{Evaluation Metrics}
\label{app:rft_metrics}

\noindent\textbf{Evaluation dataset:}
We evaluate the base Kiwi-Edit model and all RFT
variants on a common set of 193 source--instruction
pairs drawn from three public video editing
benchmarks. We include all 93 style-editing tasks
from the IVEBench short split, all 58 global-style
tasks from OpenVE-Bench, and 42 pure stylization
tasks from V2VBench~\cite{sun2024v2vbench}. For V2VBench, we exclude
13 compound tasks that combine stylization with
other editing operations, retaining all eligible
pure-style tasks. The evaluation set is defined
by task type rather than model performance,
and no samples are selected based on generation
results. The same 193 cases are also used for
the human preference evaluation described in
Appendix~\ref{app:rft_human_eval}.

\begin{table}[t]
\centering
\caption{
\textbf{Composition of the RFT evaluation set.}
All eligible pure-style editing tasks from
three public benchmarks are included.
}
\label{tab:rft_eval_data}
\small
\setlength{\tabcolsep}{6pt}
\begin{tabular}{@{}lc@{}}
\toprule
Benchmark & Cases \\
\midrule
IVEBench (short split, style) & 93 \\
OpenVE-Bench (global style) & 58 \\
V2VBench (pure stylization) & 42 \\
\midrule
\textbf{Total} & \textbf{193} \\
\bottomrule
\end{tabular}
\end{table}

\noindent\textbf{Video generation protocol:}
All evaluated models receive identical source
videos and editing instructions. We generate
one edited video per case using a fixed random
seed of 0. Inference uses 50 flow-sampling steps,
classifier-free guidance scale 1.0, and flow
shift 5.0. Videos are generated at 16 fps,
with a maximum spatial resolution of
921,600 pixels ($\leq1280\times720$).

For each source video, we use at most the
first 81 frames and adjust the processed
sequence length to satisfy the $4k+1$
frame-length requirement.
For V2VBench, the source videos contain 24
frames; we therefore generate 25 frames
and use the first 24 frames for evaluation.

\noindent\textbf{Evaluation metrics:}
We report five metrics covering instruction
compliance and complementary aspects of
source preservation:

\begin{itemize}
    \item \textbf{Instruction Following (IF):}
    The instruction-following score from
    OpenVE-Bench, measuring whether the
    requested transformation is executed.
    Higher is better.

    \item \textbf{Structure Distance (SD):}
    The structure-distance metric from
    FiVE-Bench, assessing structural
    discrepancies between source and edited
    videos. Lower is better.

    \item \textbf{Motion Alignment (MA):}
    The motion-alignment metric from
    V2VBench, assessing consistency of motion
    between the source and edited videos.
    Higher is better.

    \item \textbf{Motion Fidelity (MF):}
    The motion-fidelity metric from IVEBench,
    evaluating preservation of source motion.
    Higher is better.

    \item \textbf{Semantic Fidelity (SF):}
    The semantic-fidelity metric from IVEBench,
    assessing preservation of source-video
    semantic content. Higher is better.
\end{itemize}

These metrics are computed using the respective
benchmark implementations and are distinct
from the DA3/RAFT-based preservation reward
used during RFT.

\noindent\textbf{Metric aggregation:}
For each metric, we report the arithmetic
mean across the 193 evaluation cases,
using one generated video per case.

For an additional depth-based geometry
analysis, one case has an unavailable depth
estimate. We exclude this case only from
the geometry calculation, rather than
assigning a score of zero, resulting in
192 valid cases. All other metrics are
aggregated over their applicable evaluation
cases.

\begin{table*}[t]
\centering
\caption{
\textbf{Detailed Human preference evaluation.}
All metrics are computed from the latest annotation
submissions, treating skipped judgments as ties.
Preference rates are computed as
$(W+0.5(T+S))/N$, tie rates as $(T+S)/N$,
and net win rates as $(W-L)/N$, where
$N=W+T+L+S$.
Each comparison contains 193 cases with three
annotations per case ($N=579$).
Raw counts are reported from the perspective of IDEdit.
}
\label{tab:rft_human_details}
\small
\setlength{\tabcolsep}{6pt}
\renewcommand{\arraystretch}{1.12}
\begin{tabular}{@{}llcccc@{}}
\toprule
Baseline & Criterion
& Preference $\uparrow$
& Win / Tie / Loss / Skip
& Tie rate
& Net win rate $\uparrow$ \\
\midrule

\multirow{3}{*}{Kiwi-Edit}
& Instruction following
& 65.8\% & 289 / 168 / 106 / 16
& 31.8\% & +31.6\% \\
& Content preservation
& 67.9\% & 287 / 209 / 80 / 3
& 36.6\% & +35.8\% \\
& Overall preference
& 70.8\% & 368 / 68 / 127 / 16
& 14.5\% & +41.6\% \\

\midrule

\multirow{3}{*}{Qwen RFT}
& Instruction following
& 89.1\% & 481 / 57 / 28 / 13
& 12.1\% & +78.2\% \\
& Content preservation
& 64.8\% & 307 / 100 / 136 / 36
& 23.5\% & +29.5\% \\
& Overall preference
& 89.2\% & 479 / 23 / 25 / 52
& 13.0\% & +78.4\% \\

\midrule

\multirow{3}{*}{VEFX RFT}
& Instruction following
& 58.6\% & 276 / 119 / 176 / 8
& 21.9\% & +17.3\% \\
& Content preservation
& 59.6\% & 266 / 153 / 155 / 5
& 27.3\% & +19.2\% \\
& Overall preference
& 62.0\% & 342 / 24 / 203 / 10
& 5.9\% & +24.0\% \\

\bottomrule
\end{tabular}
\end{table*}

\subsection{Human Preference Evaluation}
\label{app:rft_human_eval}

\noindent\textbf{Evaluation protocol:}
We conduct a pairwise human preference study to
evaluate preservation-guided RFT. We compare our
IDEdit-guided RFT model (200 training steps,
75/25 preservation/instruction reward weighting)
against the original Kiwi-Edit, Kiwi-Edit with
Qwen3-VL-8B reward tuning, and Kiwi-Edit with
VEFX-4B reward tuning.

We use the same 193 global style editing cases
described in Appendix~\ref{app:rft_metrics}.
For each baseline comparison, three annotators
independently assess all 193 video pairs,
yielding 579 pairwise assessments per baseline
and 1,737 assessments across all three baselines.

\noindent\textbf{Annotation interface and criteria:}
Each comparison displays the source video and two
anonymized edited videos, labeled A and B.
The left--right ordering is randomized to avoid
presentation bias. Annotators evaluate each pair
along three dimensions:
\begin{itemize}
    \item \textbf{Instruction following:}
    Which video better executes the requested
    editing instruction?
    \item \textbf{Content preservation:}
    Which video better maintains source content,
    identity, geometry, and motion, excluding
    changes required by the instruction?
    \item \textbf{Overall preference:}
    Which edited video provides the better
    overall editing result?
\end{itemize}
For each dimension, annotators choose A, B,
tie, or skip. The tie option captures
comparisons without a clear preference,
while skip excludes judgments that cannot
be reliably made.

\noindent\textbf{Preference aggregation:}
We assign a score of 1 when \methodname{} is
preferred, 0 when the baseline is preferred,
and 0.5 for both ties and skipped judgments.
For each criterion $m$, we compute
\begin{equation}
P_m = \frac{1}{3N}
\sum_{i=1}^{N}\sum_{j=1}^{3}s_{i,j}^{(m)},
\qquad N=193.
\end{equation}
Since each case receives three annotations,
this aggregation assigns equal weight to
each source--instruction pair.

\noindent\textbf{Human preference results:}
We report detailed statistics based on the latest
annotation submissions. Table~\ref{tab:rft_human_details}
presents the resulting preference rates and raw
annotation counts.

Compared with the original Kiwi-Edit, our RFT
model is preferred for instruction following
(65.8\%), content preservation (67.9\%),
and overall quality (70.8\%).
Against Qwen-reward RFT, the corresponding
preference rates are 89.1\%, 64.8\%, and
89.2\%. Compared with VEFX-reward RFT,
they are 58.6\%, 59.6\%, and 62.0\%.

These results consistently favor IDEdit across
all three comparison dimensions. In particular,
the simultaneous improvements in instruction
following and preservation provide evidence
that the preservation improvements are not
solely explained by suppressing the intended edits.

\section{Additional Ablations}
\label{app:additional_ablation}

\subsection{Effect of Reward Weighting}
\label{app:reward_weighting}

\noindent\textbf{Preservation--instruction trade-off:}
We investigate the effect of balancing 4D
preservation and instruction-following rewards
during RFT. Table~\ref{tab:reward_weighting}
compares four weighting configurations under
the same training setup.

Optimizing preservation alone (100/0) achieves
the strongest structural and motion consistency,
with a structure distance of 39.74 and motion
alignment of $-1.97$, but substantially reduces
instruction following to 3.21. Conversely,
instruction-only optimization (0/100) yields
the highest instruction-following score (3.97)
but much weaker source preservation, with
structure distance increasing to 76.07.

Our balanced 75/25 configuration substantially
improves instruction following over preservation-
only optimization (3.74 vs.\ 3.21), while
retaining strong structural and motion
preservation (SD 43.57, MA $-2.03$).
Increasing the instruction weight to 50\%
further improves instruction following to 3.94,
but degrades structure distance to 53.20
and motion alignment to $-2.24$.

These results illustrate the trade-off between
executing the requested transformation and
preserving source geometry and motion.
We adopt 75/25 to maintain substantial
preservation gains without the pronounced
reduction in instruction adherence observed
under preservation-only optimization.

\begin{table}[t]
\centering
\caption{
\textbf{Effect of preservation/instruction reward weighting.}
We vary the relative weights of 4D preservation
and instruction-following rewards under the
same RFT training setup.
\textbf{Bold} and \underline{underline} indicate
the best and second-best results, respectively.
}
\label{tab:reward_weighting}
\scriptsize
\setlength{\tabcolsep}{3.5pt}
\renewcommand{\arraystretch}{1.08}

\begin{tabular*}{\columnwidth}{
@{\extracolsep{\fill}}lccccc@{}}
\toprule
& \multicolumn{1}{c}{Instruction}
& \multicolumn{4}{c}{Source Preservation} \\
\cmidrule(lr){2-2}
\cmidrule(lr){3-6}

Pres./Inst.
& IF$\uparrow$
& SD$\downarrow$
& MA$\uparrow$
& MF$\uparrow$
& SF$\uparrow$ \\
\midrule

100/0
& 3.21
& \textbf{39.74}
& \textbf{-1.97}
& \textbf{0.85}
& \textbf{0.92} \\

75/25 (Ours)
& 3.74
& \underline{43.57}
& \underline{-2.03}
& \underline{0.84}
& \textbf{0.92} \\

50/50
& \underline{3.94}
& 53.20
& -2.24
& 0.83
& 0.90 \\

0/100
& \textbf{3.97}
& 76.07
& -2.44
& 0.83
& 0.90 \\

\bottomrule
\end{tabular*}
\vspace{-2mm}
\end{table}

\subsection{Comparison with Appearance-Based Rewards}
\label{app:appearance_reward_ablation}

\noindent\textbf{Alternative preservation rewards:}
We further investigate whether conventional
appearance-based similarity metrics can provide
effective preservation supervision during RFT.
Specifically, we replace the 4D preservation
component in our reward with SSIM or DINO
similarity, while keeping the RFT training
configuration and preservation/instruction
weighting unchanged.

Table~\ref{tab:rft_appearance_rewards} compares
these alternatives with IDEdit-guided RFT
on the same 193 global style editing cases.
Both SSIM and DINO rewards improve source
preservation over the original Kiwi-Edit model.
However, IDEdit achieves substantially lower
structure distance (43.57) than SSIM (60.29)
and DINO (55.29), and stronger motion alignment
($-2.03$ versus $-2.26$ and $-2.28$,
respectively).

Compared with both SSIM and DINO rewards,
\methodname{} achieves stronger structural,
motion, and semantic preservation while
maintaining competitive instruction following.

\begin{table}[t]
\centering
\caption{
\textbf{Comparison with appearance-based preservation
rewards in RFT.}
All reward variants use the same training
configuration and preservation/instruction
weighting. Higher IF, MA, MF, and SF are
better; lower SD is better.
}
\label{tab:rft_appearance_rewards}
\scriptsize
\setlength{\tabcolsep}{3.5pt}
\renewcommand{\arraystretch}{1.08}

\begin{tabular*}{\columnwidth}{
@{\extracolsep{\fill}}lccccc@{}}
\toprule
& \multicolumn{1}{c}{Instruction}
& \multicolumn{4}{c}{Source Preservation} \\
\cmidrule(lr){2-2}
\cmidrule(lr){3-6}

Method
& IF$\uparrow$
& SD$\downarrow$
& MA$\uparrow$
& MF$\uparrow$
& SF$\uparrow$ \\
\midrule

Kiwi-Edit
& 3.89 & 85.48 & -2.54 & 0.82 & 0.88 \\

+ RFT (SSIM)
& 3.65 & 60.29 & -2.26 & 0.83 & 0.89 \\

+ RFT (DINO)
& 3.71 & 55.29 & -2.28
& 0.83 & 0.90 \\

+ RFT (IDEdit)
& \textbf{3.74} & \textbf{43.57} & \textbf{-2.03}
& \textbf{0.84} & \textbf{0.92} \\

\bottomrule
\end{tabular*}
\vspace{-2mm}
\end{table}

\subsection{Robustness to Appearance Transformations}
\label{app:style_robustness}

\noindent\textbf{Experimental setup:}
We evaluate the robustness of IDEdit to appearance
changes that preserve the underlying scene geometry
and motion. We select 50 source videos and apply
ten controlled photometric transformations to each
video, including brightness, contrast, and saturation
adjustments at different intensities, grayscale
conversion, and color inversion. Each transformation
is applied consistently across frames, without
changing spatial coordinates or temporal ordering.
We evaluate SSIM, geometric consistency
($S_{\mathrm{3D}}$), optical-flow consistency
($S_{\mathrm{flow}}$), and their combined score
($S_{\mathrm{4D}}$) between each source video and
its transformed counterpart. Table~\ref{tab:appearance_robustness}
reports the mean scores over the 50 videos for
each transformation.

\begin{table}[t]
\centering
\caption{
\textbf{Robustness to controlled appearance transformations.}
We apply each photometric transformation to the same
50 source videos without altering geometry or motion.
All values are averaged over the 50 video pairs.
Higher scores indicate stronger consistency with
the original video.
}
\label{tab:appearance_robustness}
\scriptsize
\setlength{\tabcolsep}{3pt}
\renewcommand{\arraystretch}{1.08}

\begin{tabular*}{\columnwidth}{
@{\extracolsep{\fill}}lcccc@{}}
\toprule
Transformation
& SSIM$\uparrow$
& $S_{\mathrm{3D}}\uparrow$
& $S_{\mathrm{flow}}\uparrow$
& $S_{\mathrm{4D}}\uparrow$ \\
\midrule
Identity
& 1.000 & 1.000 & 1.000 & 1.000 \\
\midrule
Brightness $\times1.2$
& 0.972 & 0.991 & 0.970 & 0.980 \\
Brightness $\times1.5$
& 0.882 & 0.984 & 0.967 & 0.976 \\
Brightness $\times1.8$
& 0.793 & 0.976 & 0.946 & 0.961 \\
\midrule
Contrast $\times1.2$
& 0.933 & 0.994 & 0.986 & 0.990 \\
Contrast $\times1.5$
& 0.822 & 0.990 & 0.978 & 0.984 \\
Contrast $\times2.0$
& 0.687 & 0.982 & 0.968 & 0.975 \\
\midrule
Saturation $\times0.7$
& 0.986 & 0.996 & 0.987 & 0.992 \\
Saturation $\times0.3$
& 0.964 & 0.992 & 0.973 & 0.982 \\
Grayscale
& 0.942 & 0.986 & 0.960 & 0.973 \\
\midrule
Color inversion
& 0.089 & 0.950 & 0.945 & 0.948 \\
\bottomrule
\end{tabular*}
\vspace{-2mm}
\end{table}

\begin{table}[t]
\centering
\caption{
\textbf{Sensitivity to structural and temporal errors.}
We report $S_{\mathrm{4D}}$ under increasing
perturbation severity. Lower scores indicate
greater detected structural or temporal
inconsistency.
}
\label{tab:structural_sensitivity}
\scriptsize
\setlength{\tabcolsep}{4pt}
\renewcommand{\arraystretch}{1.08}

\begin{tabular*}{\columnwidth}{
@{\extracolsep{\fill}}lccc@{}}
\toprule
Perturbation
& Mild
& Moderate
& Strong \\
\midrule

Spatial warp (2/5/10\%)
& 0.950 & 0.809 & 0.614 \\

Frame freezing (4/8/16 frames)
& 0.985 & 0.746 & 0.672 \\

Temporal jitter ($\pm4/\pm16/\pm64$)
& 0.940 & 0.754 & 0.622 \\

\bottomrule
\end{tabular*}
\vspace{-2mm}
\end{table}
\noindent\textbf{Results:}
As shown in Table~\ref{tab:appearance_robustness},
$S_{\mathrm{4D}}$ remains above 0.94 across all
tested photometric transformations, despite
substantial decreases in pixel-level similarity.
For example, strong contrast adjustment reduces
SSIM to 0.687, while $S_{\mathrm{4D}}$ remains
at 0.975. Under color inversion, SSIM drops
to 0.089, whereas $S_{\mathrm{3D}}$ and
$S_{\mathrm{flow}}$ remain at 0.950 and 0.945,
yielding $S_{\mathrm{4D}}=0.948$.

These results indicate that the geometry--motion
preservation score is substantially less sensitive
to photometric changes than pixel-based similarity.
This supports the use of relative geometry and
motion signals for evaluating preservation under
appearance-changing video edits.

\begin{figure*}[t]
\centering
\includegraphics[
    width=\textwidth
]{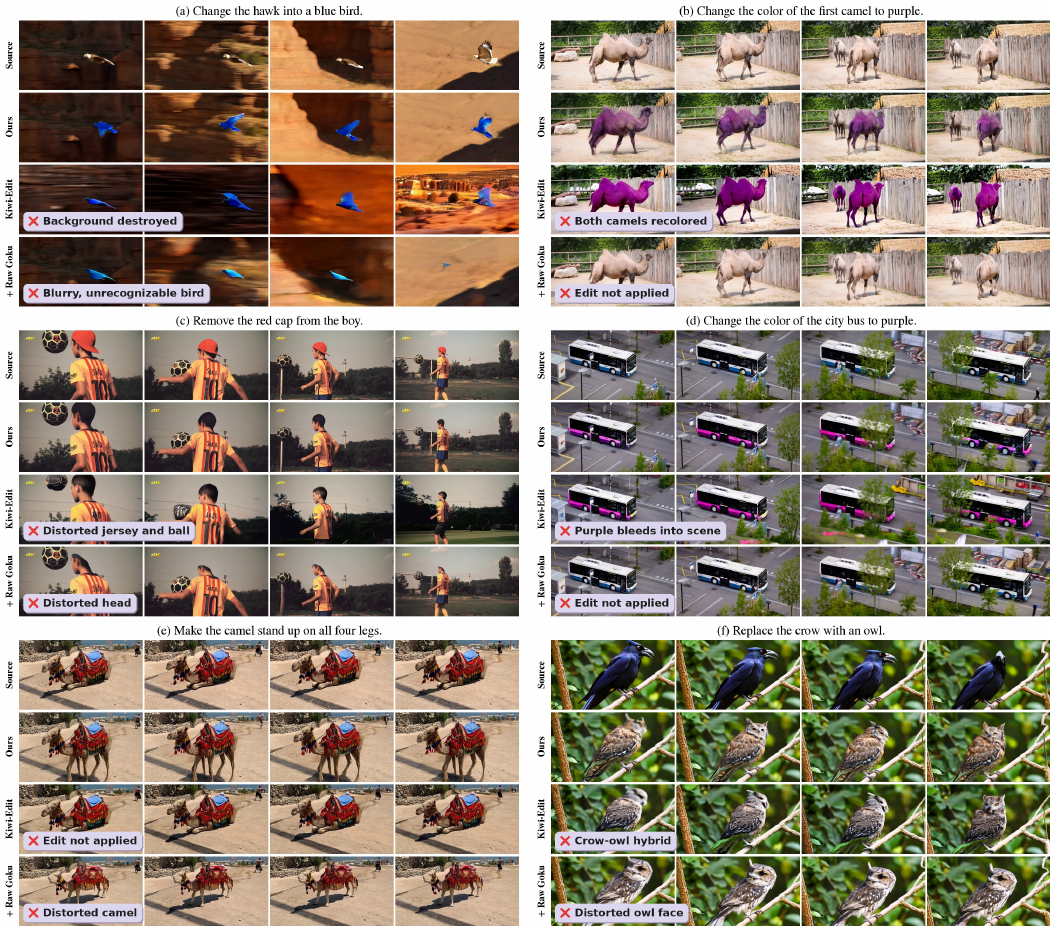}
\caption{
\textbf{Additional qualitative results of
preservation-guided SFT.}
We compare IDEdit-filtered SFT (Ours) against
the original Kiwi-Edit and Kiwi-Edit
fine-tuned on unfiltered Goku pairs.
(a,b,d) Our model performs targeted
appearance changes while avoiding unintended
background modifications or changes to
other objects.
(c) Our model removes the requested object
while preserving the surrounding subject.
(e) Our model better follows the requested
pose modification without introducing
severe deformation.
(f) Our model produces a more faithful
object replacement, avoiding incomplete
or distorted transformations.
Each row shows temporally ordered frames
from the corresponding video.
}
\label{fig:additional_sft_qual}
\end{figure*}

\subsection{Sensitivity to Structural and Motion Errors}
\label{app:structural_sensitivity}

\noindent\textbf{Experimental setup:}
To complement the appearance robustness analysis,
we evaluate whether IDEdit detects controlled
structural and temporal inconsistencies. We
introduce three types of perturbations at
increasing severity levels: (1) smooth spatial
warping with displacement magnitudes of 2\%,
5\%, and 10\% of the image width; (2) frame
freezing with hold lengths of 4, 8, and 16 frames;
and (3) temporal jitter with frame-index
perturbations of up to $\pm4$, $\pm16$, and
$\pm64$ frames.

For each perturbation, we compute
$S_{\mathrm{4D}}$ between the source video
and its perturbed counterpart. We report
the mean preservation score at each
perturbation severity.

\noindent\textbf{Results:}
As shown in Table~\ref{tab:structural_sensitivity},
$S_{\mathrm{4D}}$ decreases monotonically with
increasing severity across all three perturbation
types. For spatial warping, the score decreases from
0.950 under mild distortion to 0.614 under
strong distortion. Similarly, increasing the
frame-freezing duration reduces the score
from 0.985 to 0.672, while stronger temporal
jitter reduces it from 0.940 to 0.622.

These results demonstrate that the 4D preservation
score is sensitive to both spatial deformation
and temporal inconsistency. Together with the
appearance robustness results in
Appendix~\ref{app:style_robustness}, this provides
complementary evidence that IDEdit can tolerate
controlled photometric transformations while
detecting structural and motion-related errors.

\begin{figure*}[t]
\centering
\includegraphics[
    width=\textwidth
]{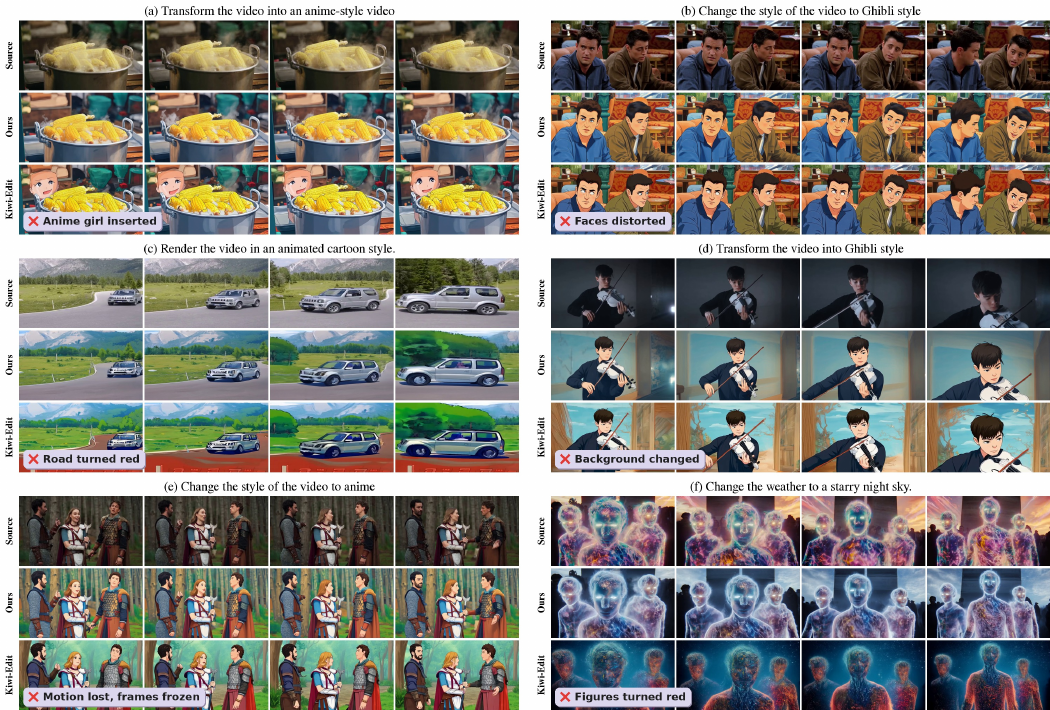}
\caption{
\textbf{Additional qualitative results of
preservation-guided RFT.}
We compare IDEdit-guided RFT (Ours) with the
original Kiwi-Edit on global appearance
transformations.
(a) Our model avoids introducing an unintended
animated character.
(b) Our model better preserves facial identity
and structure under Ghibli stylization.
(c) Our model preserves the road appearance
and scene layout during cartoon stylization.
(d) Our model better retains the original
background composition.
(e) Our model maintains temporal progression,
whereas the baseline exhibits reduced motion.
(f) Our model avoids unintended recoloring
of foreground subjects.
Columns show temporally ordered video frames.
}
\label{fig:additional_rft_qual}
\end{figure*}

\subsection{Limitations and Failure Cases}
\label{app:failure_analysis}

While IDEdit provides effective preservation signals,
its reliability depends on the underlying visual
estimators. For local edits, inaccurate VLM localization
or SAM3 segmentation may incorrectly attribute intended
changes to preserved regions, leading to erroneous
leakage penalties. For global appearance transformations,
monocular depth and optical-flow estimates may become
unreliable under severe stylization, occlusion, or rapid
motion, potentially affecting the 4D consistency score.

Furthermore, preservation rewards alone do not guarantee
successful instruction execution. As shown in
Table~\ref{tab:reward_weighting}, preservation-only RFT
achieves strong structural consistency but substantially
reduces instruction following. Our combined reward
mitigates this trade-off, although it does not eliminate
the possibility of conservative editing or reward
exploitation.

\section{Additional Qualitative Results}
\label{app:qualitative}

\subsection{Preservation-Guided SFT}
\label{app:qualitative_sft}

Figure~\ref{fig:additional_sft_qual} presents
additional qualitative comparisons between
IDEdit-filtered SFT, the original Kiwi-Edit,
and Kiwi-Edit fine-tuned on unfiltered Goku
data. Across object recoloring, removal,
replacement, and pose modification tasks,
IDEdit-filtered SFT produces more faithful
edits while better preserving unrelated
scene content.

In particular, conventional or unfiltered-data
fine-tuning may introduce unintended
background modifications, recolor multiple
objects, distort object appearance, or fail
to execute the requested edit. In contrast,
IDEdit-filtered SFT more consistently
restricts modifications to the intended
target and preserves surrounding content.

\subsection{Preservation-Guided RFT}
\label{app:qualitative_rft}

Figure~\ref{fig:additional_rft_qual} presents
additional qualitative comparisons between
IDEdit-guided RFT and the original Kiwi-Edit
model on global appearance transformations.
Both models receive identical source videos
and editing instructions.

Across different artistic styles, our
preservation-guided RFT model more consistently
maintains source content, scene composition,
object identity, and motion. In particular,
the base model may introduce unintended
objects, distort facial structure, alter
unrelated background regions, or suppress
temporal dynamics. In contrast, IDEdit-guided
RFT produces the requested appearance
transformations while better retaining the
underlying source-video structure and content.

\section{Additional Related Work}
\label{app:additional_related}

\noindent\textbf{Video editing architectures and controllability:}
Beyond the methods discussed in Sec.~\ref{sec:related},
prior work explores efficient and consistent video editing
through randomized noise shuffling, attention manipulation,
diffusion feature transfer, and consistency-based inference
~\cite{kara2024rave,wu2024fairy,ku2024anyv2v,
Gu2024VIAUS,Liu2024BlendedLD,
zhang2025fastvideoedit,Chen_2025_ICCV,
Zhu_2025_CVPR}.
More recent approaches investigate streaming generation,
local and global control, and diverse editing paradigms
~\cite{decart2025lucyedit,zhao2026sana,
xiao2026joyai,Litman_2026_CVPR,
Juvekar2026OneEM,Lim2026OSVEOS,
Zheng_2026_CVPR}.
These methods primarily improve editing flexibility,
efficiency, and temporal coherence, complementing
our focus on evaluating edit-conditioned preservation.

\noindent\textbf{Instruction-guided editing and data construction:}
Recent works improve instruction-based editing through
visual prompting, grounded reasoning, compositional editing,
and large-scale synthetic data construction
~\cite{zhang2025visual,Zhang2025InstructVEditAH,
Zhou2026ThinkV2VUT,long2026coinve,
Chen2026JAVEDITJA,Li_2026_CVPR,
Pu_2026_WACV}.
Other studies explore transferring image editing capabilities
to video generation architectures
~\cite{Zhang_2026_CVPR,Rotstein_2025_CVPR}.
Although such approaches broaden editing capabilities
and supervision, our method focuses on identifying
preservation violations in generated editing pairs
and using these signals for training.

\noindent\textbf{Motion and structural consistency:}
Motion-aware video editing methods disentangle
appearance and motion, incorporate temporal priors,
or explicitly control object and camera trajectories
~\cite{Zhong2024DeCoDH,Zuo2024EditYourMotionSD,
Burgert2025MotionV2VEM,Mishra_2025_ICCV,
Lee_2026_CVPR,chang2026geometry}.
Related work also investigates subject-driven editing
and feature correspondence to maintain identity
and structural consistency
~\cite{Huang_2025_ICCV,gu2024videoswap,
Wang2024COVEUT}.
Rather than enforcing a fixed preservation constraint
during generation, we evaluate which properties should
remain unchanged under different editing instructions
and incorporate these signals into data filtering
and reward-guided optimization.

\section*{LLM Usage Statement}

Large language models, including OpenAI's ChatGPT, were used to assist with manuscript editing, language refinement, figure generation (e.g., writing Matplotlib code), code development, debugging, and experiment management (e.g., monitoring training progress, visualizing output/training curve, and automating job submissions). All AI-assisted outputs were carefully reviewed and verified by the authors. All research ideas, methodological contributions, experimental analyses, and scientific conclusions were independently developed by the authors, who take full responsibility for the content of this paper.

\end{document}